\documentclass[10pt,twocolumn,letterpaper]{article}
\usepackage[T1]{fontenc}   %

\usepackage[pagenumbers]{cvpr}

\usepackage{graphicx}
\usepackage{amsmath}
\usepackage{amssymb}
\usepackage{booktabs}
\usepackage{multirow}

\definecolor{cvprblue}{RGB}{54,125,189} %
\usepackage[pagebackref,breaklinks,colorlinks,allcolors=cvprblue]{hyperref}
\hypersetup{pdftitle={How Many Frames Does It Take? A Multimodal Benchmark for Animal Video Re-Identification},pdfauthor={Jan Petermann, Jonas Leo M\"uller, Julian Deyerler, Jonas S\"uskind, Ingrid Brehm, Ralph Simon, Melanie Clapham, Sara Beery, Bjoern Eskofier, Matthias Zuerl}}

\def\confName{CVPR}
\def\confYear{2027}

\usepackage{xcolor}
\usepackage{colortbl}
\newcommand{\benchmarkname}{AnimalMM-ReID}
\newcommand{\benchmarkdescription}{A Multi-Modal Animal Re-Identification Benchmark}
\newcommand{\bat}{BatMM-ID}
\newcommand{\polar}{PolarBearMM-ID}
\newcommand{\grizzly}{GrizzlyMM-ID}
\newcommand{\polaroriginal}{PolarBearVidID}
\newcommand{\AppData}{Appendix~A}    %
\newcommand{\AppSplits}{Appendix~A}  %
\newcommand{\AppModels}{Appendix~B}  %
\newcommand{\AppQone}{Appendix~C}    %
\newcommand{\AppQtwo}{Appendix~C}    %
\newcommand{\sd}[1]{\textsubscript{\scriptsize$\pm$#1}} %
\usepackage{tikz}                               %
\usetikzlibrary{arrows.meta}
\definecolor{ovRGB}{HTML}{0072B2}   %
\definecolor{ovSil}{HTML}{D55E00}   %
\definecolor{ovPose}{HTML}{009E73}  %
\definecolor{ovGrey}{HTML}{6E6E6E}
\definecolor{ovLight}{HTML}{F3F3F3}
\definecolor{hdF}{HTML}{E69F00}     %
\definecolor{hdH}{HTML}{CC79A7}     %
\tikzset{
  ov/.style={x=1cm, y=1cm, font=\scriptsize, line cap=round, line join=round},
  ov txt/.style={anchor=west, inner sep=0pt, align=left},
  ov gtxt/.style={anchor=west, inner sep=0pt, text=ovGrey},
  ov stp/.style={-{Stealth[length=2.5pt,width=2.5pt]}, line width=0.5pt, draw=ovGrey},
  ov ln/.style={line width=0.5pt, draw=ovGrey},
  pics/thumb/.style={code={%
      \fill[ovRGB!14] (0,0) rectangle (0.27,0.18);
      \fill[ovRGB!30] (0,0) rectangle (0.27,0.05);
      \fill[ovRGB!75!black] (0.135,0.09) ellipse [x radius=0.06, y radius=0.03];
      \draw[ovRGB, line width=0.3pt] (0,0) rectangle (0.27,0.18);
  }},
  pics/vec/.style={code={%
      \foreach \k/\s in {0/75,1/35,2/90,3/50} \fill[#1!\s] (0,\k*0.062) rectangle ++(0.07,0.056);
  }},
}

\expandafter\def\csname zimgA@BatVID_rgb\endcsname{\includegraphics[width=5.1cm,height=0.68cm]{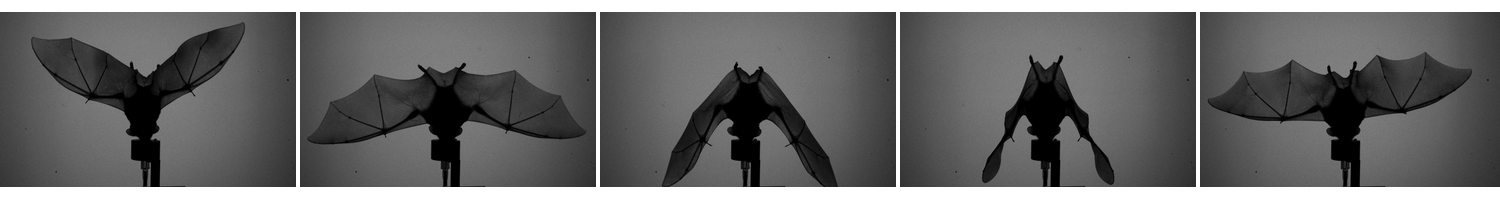}}
\expandafter\def\csname zimgA@BatVID_sil\endcsname{\includegraphics[width=5.1cm,height=0.68cm]{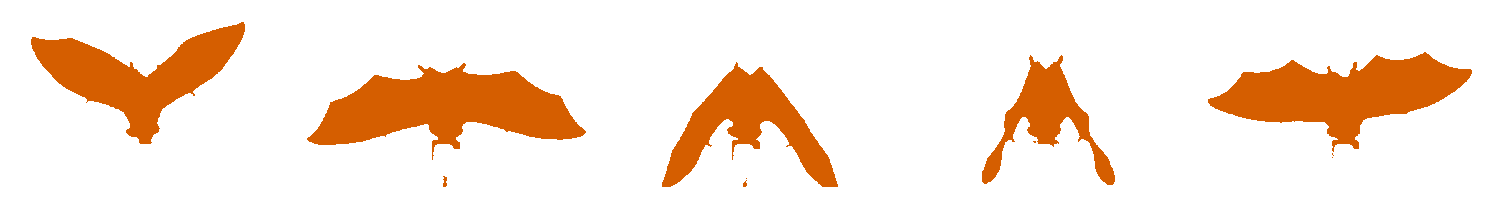}}
\expandafter\def\csname zimgA@BatVID_pose\endcsname{\includegraphics[width=5.1cm,height=0.68cm]{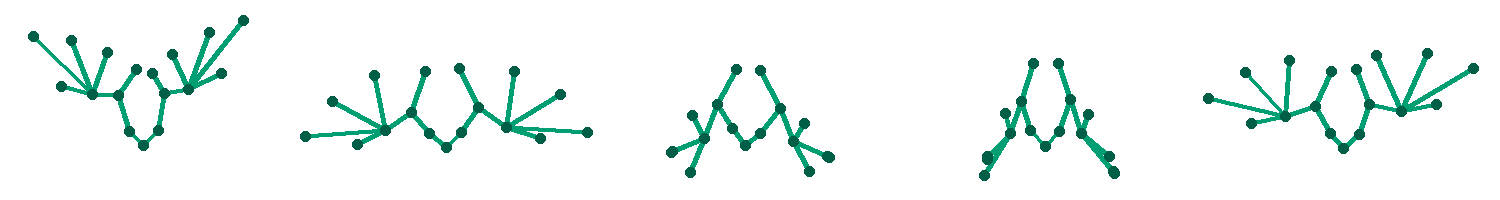}}
\expandafter\def\csname zimgA@Polar_rgb\endcsname{\includegraphics[width=5.1cm,height=0.68cm]{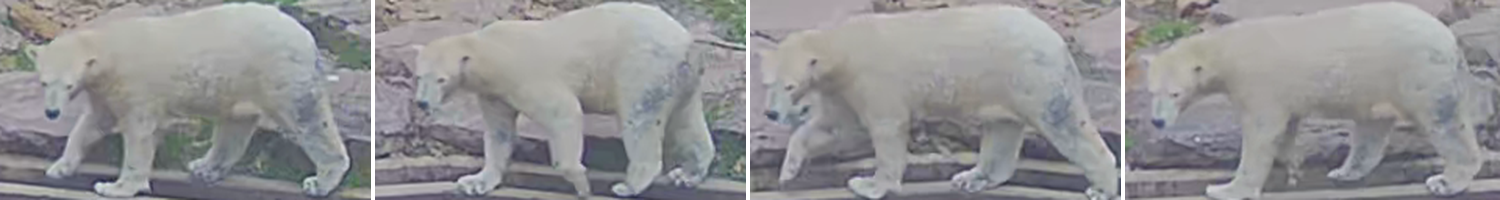}}
\expandafter\def\csname zimgA@Polar_sil\endcsname{\includegraphics[width=5.1cm,height=0.68cm]{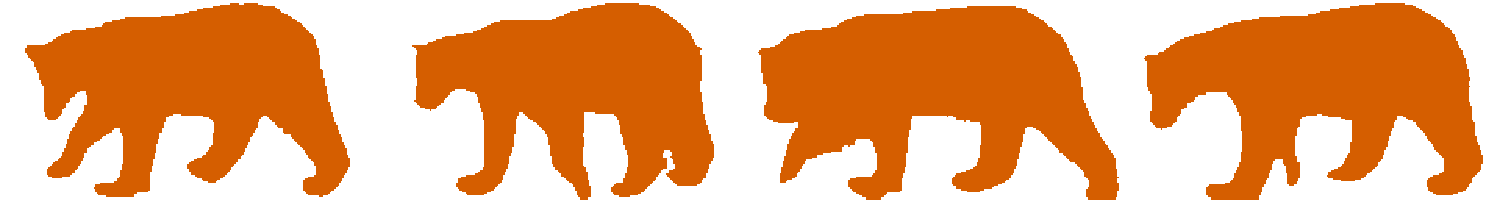}}
\expandafter\def\csname zimgA@Polar_pose\endcsname{\includegraphics[width=5.1cm,height=0.68cm]{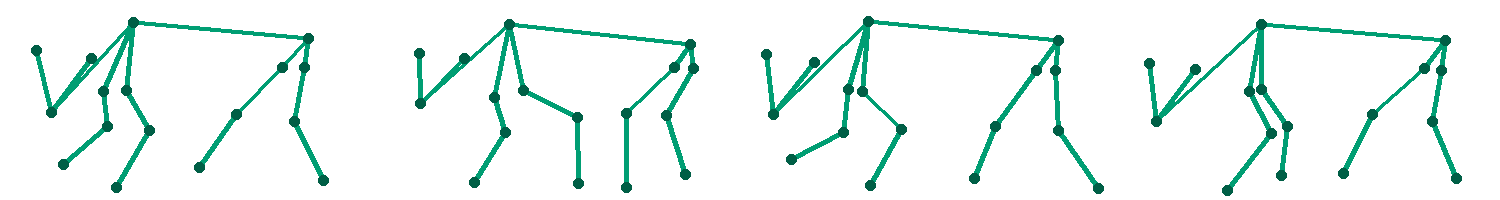}}
\expandafter\def\csname zimgA@GrizzlyVID_rgb\endcsname{\includegraphics[width=5.1cm,height=0.68cm]{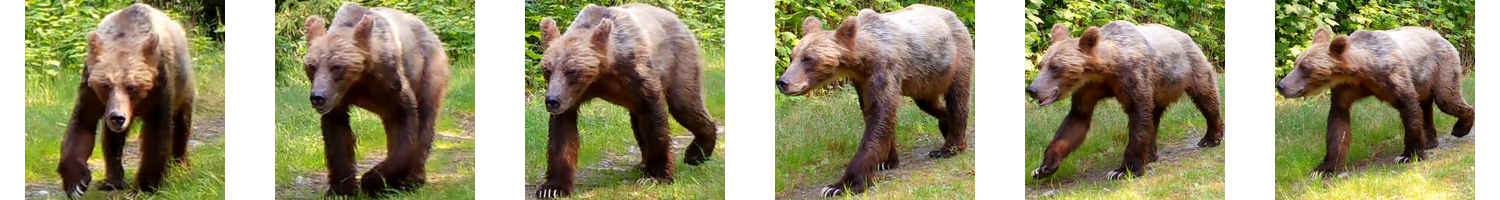}}
\expandafter\def\csname zimgA@GrizzlyVID_sil\endcsname{\includegraphics[width=5.1cm,height=0.68cm]{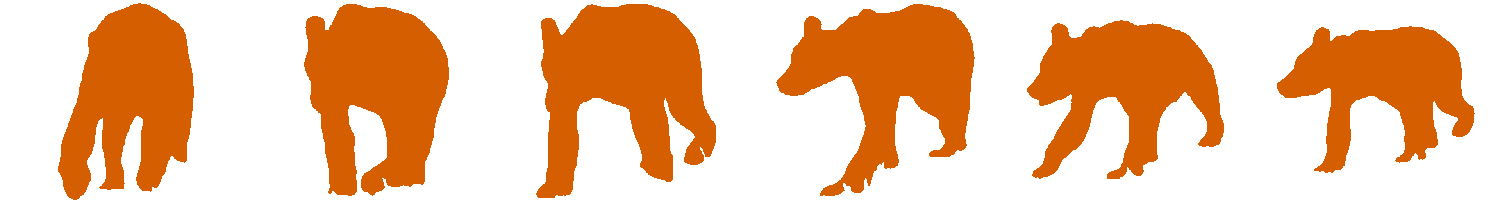}}
\expandafter\def\csname zimgA@GrizzlyVID_pose\endcsname{\includegraphics[width=5.1cm,height=0.68cm]{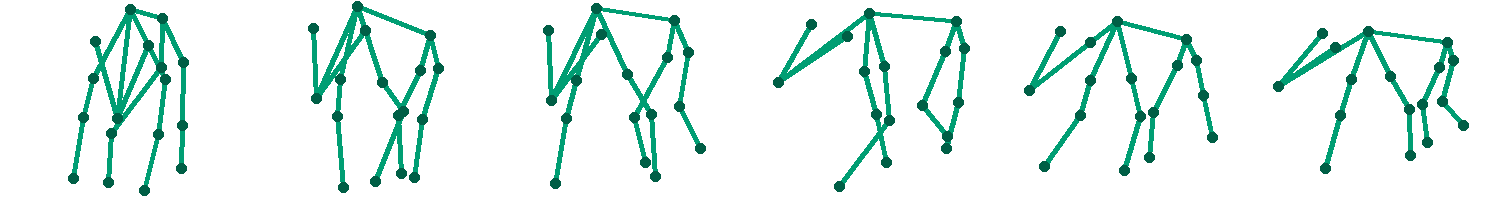}}
\expandafter\def\csname zimgB@0\endcsname{\includegraphics[width=0.45cm,height=0.29cm]{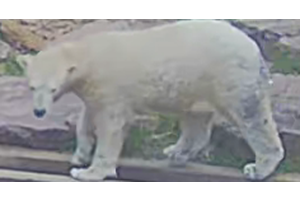}}
\expandafter\def\csname zimgB@2\endcsname{\includegraphics[width=0.45cm,height=0.29cm]{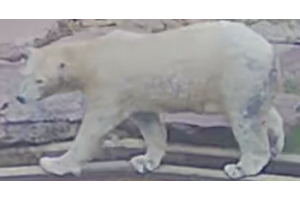}}
\expandafter\def\csname zimgB@4\endcsname{\includegraphics[width=0.45cm,height=0.29cm]{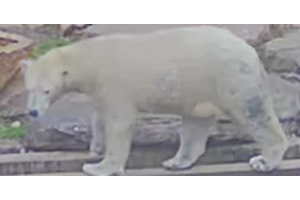}}
\expandafter\def\csname zimgC@A_rgb\endcsname{\includegraphics[width=\fw, height=\fh]{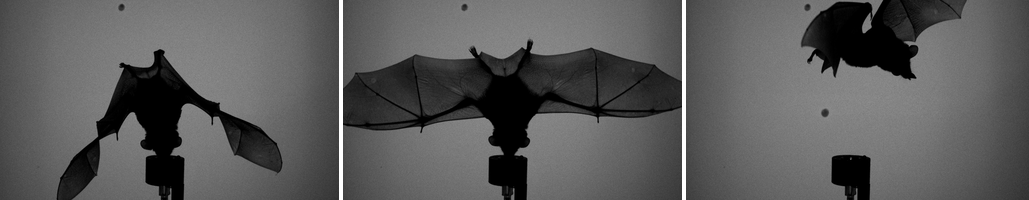}}
\expandafter\def\csname zimgC@A_sil\endcsname{\includegraphics[width=\fw, height=\fh]{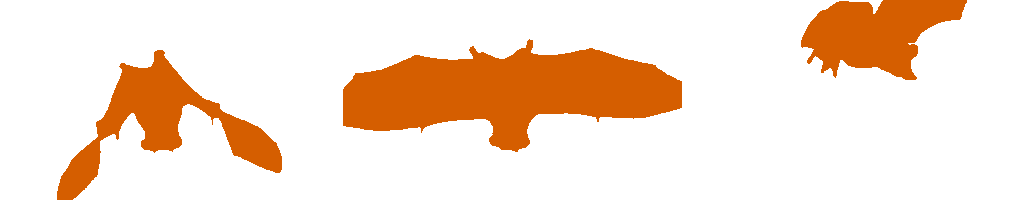}}
\expandafter\def\csname zimgC@A_pose\endcsname{\includegraphics[width=\fw, height=\fh]{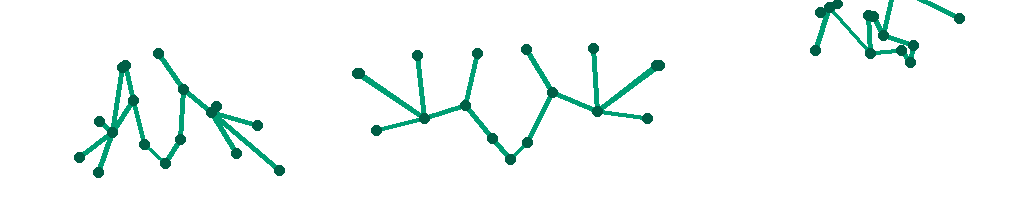}}
\expandafter\def\csname zimgC@B_rgb\endcsname{\includegraphics[width=\fw, height=\fh]{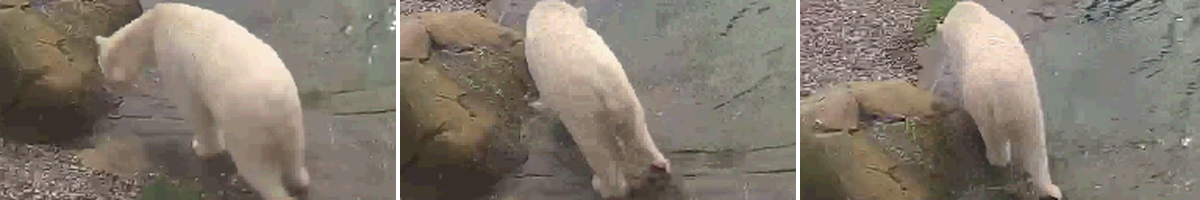}}
\expandafter\def\csname zimgC@B_sil\endcsname{\includegraphics[width=\fw, height=\fh]{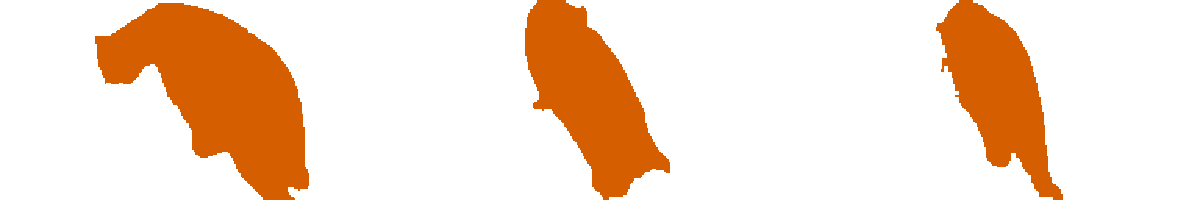}}
\expandafter\def\csname zimgC@B_pose\endcsname{\includegraphics[width=\fw, height=\fh]{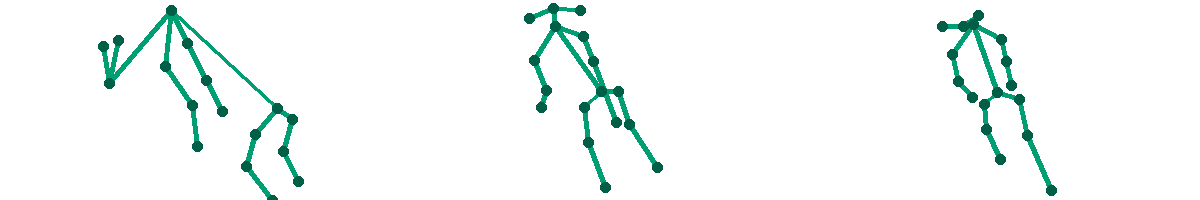}}
\expandafter\def\csname zimgC@C_rgb\endcsname{\includegraphics[width=\fw, height=\fh]{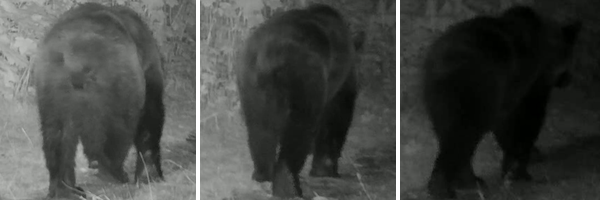}}
\expandafter\def\csname zimgC@C_sil\endcsname{\includegraphics[width=\fw, height=\fh]{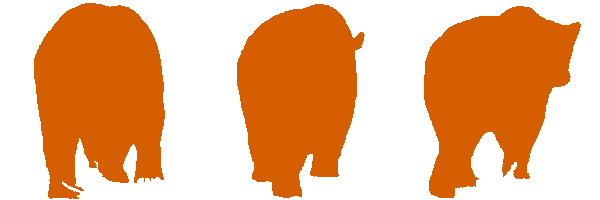}}
\expandafter\def\csname zimgC@C_pose\endcsname{\includegraphics[width=\fw, height=\fh]{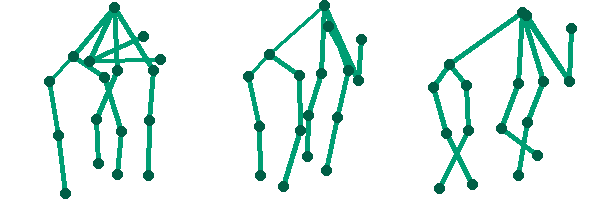}}                    %

\begin{document}

\title{How Many Frames Does It Take?\\A Multimodal Benchmark for Animal Video Re-Identification}

\author{Jan Petermann$^{1,2}$, Jonas Leo Müller$^{1,2,3}$, Julian Deyerler$^{3}$, Jonas Süskind$^{3}$, Ingrid Brehm$^{4}$, \\ Ralph Simon$^{5,6}$, Melanie Clapham$^{7}$, Sara Beery$^{8}$, Bjoern Eskofier$^{1,2,3,9,10}$, Matthias Zuerl$^{3,*}$ \\
\parbox{\dimexpr\textwidth-2\tabcolsep\relax}{\centering\footnotesize\vspace{2pt} \mbox{$^{1}$\,\textit{Institute for AI in Medicine, LMU Hospital, Munich, Germany}} \quad \mbox{$^{2}$\,\textit{Munich Center for Machine Learning (MCML), Munich, Germany}} \quad \mbox{$^{3}$\,\textit{Department Artificial Intelligence in Biomedical Engineering, FAU Erlangen-Nürnberg, Erlangen, Germany}} \quad \mbox{$^{4}$\,\textit{Chair of Animal Physiology, FAU Erlangen-Nürnberg, Erlangen, Germany}} \quad \mbox{$^{5}$\,\textit{Behavioral Ecology and Conservation Lab, Nuremberg Zoo, Nuremberg, Germany}} \quad \mbox{$^{6}$\,\textit{Pattern Recognition Lab, FAU Erlangen-Nürnberg, Erlangen, Germany}} \quad \mbox{$^{7}$\,\textit{BearID Project, Sooke, BC, Canada}} \quad \mbox{$^{8}$\,\textit{MIT, Cambridge, USA}} \quad \mbox{$^{9}$\,\textit{Chair of AI-supported Therapy Decisions, LMU Munich, Munich, Germany}} \quad \mbox{$^{10}$\,\textit{Institute of AI for Health, Helmholtz Zentrum München, Neuherberg, Germany}}} \\
$^{*}$\footnotesize\textit{Corresponding author: matthias.zuerl@fau.de}
 }
\twocolumn[{\renewcommand\twocolumn[1][]{#1}\maketitle\makeatletter\providecommand{\fone}[1]{\csname fone@#1\endcsname}\makeatother
\expandafter\def\csname fone@BatVID:tracks:train\endcsname{2,461}
\expandafter\def\csname fone@BatVID:frames:train\endcsname{196k}
\expandafter\def\csname fone@BatVID:ids:train\endcsname{31}
\expandafter\def\csname fone@BatVID:tracks:validation_query\endcsname{345}
\expandafter\def\csname fone@BatVID:frames:validation_query\endcsname{27k}
\expandafter\def\csname fone@BatVID:ids:validation_query\endcsname{22}
\expandafter\def\csname fone@BatVID:tracks:test_query\endcsname{879}
\expandafter\def\csname fone@BatVID:frames:test_query\endcsname{70k}
\expandafter\def\csname fone@BatVID:ids:test_query\endcsname{23}
\expandafter\def\csname fone@BatVID:share:test_query\endcsname{0.263}
\expandafter\def\csname fone@Polar:tracks:train\endcsname{813}
\expandafter\def\csname fone@Polar:frames:train\endcsname{60k}
\expandafter\def\csname fone@Polar:ids:train\endcsname{21}
\expandafter\def\csname fone@Polar:tracks:validation_query\endcsname{143}
\expandafter\def\csname fone@Polar:frames:validation_query\endcsname{11k}
\expandafter\def\csname fone@Polar:ids:validation_query\endcsname{21}
\expandafter\def\csname fone@Polar:tracks:test_query\endcsname{360}
\expandafter\def\csname fone@Polar:frames:test_query\endcsname{27k}
\expandafter\def\csname fone@Polar:ids:test_query\endcsname{21}
\expandafter\def\csname fone@Polar:share:test_query\endcsname{0.307}
\expandafter\def\csname fone@GrizzlyVID:tracks:train\endcsname{1,136}
\expandafter\def\csname fone@GrizzlyVID:frames:train\endcsname{380k}
\expandafter\def\csname fone@GrizzlyVID:ids:train\endcsname{43}
\expandafter\def\csname fone@GrizzlyVID:tracks:validation_query\endcsname{202}
\expandafter\def\csname fone@GrizzlyVID:frames:validation_query\endcsname{62k}
\expandafter\def\csname fone@GrizzlyVID:ids:validation_query\endcsname{30}
\expandafter\def\csname fone@GrizzlyVID:tracks:test_query\endcsname{446}
\expandafter\def\csname fone@GrizzlyVID:frames:test_query\endcsname{146k}
\expandafter\def\csname fone@GrizzlyVID:ids:test_query\endcsname{36}
\expandafter\def\csname fone@GrizzlyVID:share:test_query\endcsname{0.282}

\begin{center}
  \begin{tikzpicture}[ov]
    \foreach \y/\lab/\col in {3.75/RGB/ovRGB, 3.0/Silhouette/ovSil, 2.25/2D pose/ovPose}
      \node[ov txt, font=\footnotesize\bfseries, text=\col] at (0,\y) {\lab};
    \node[ov txt, font=\footnotesize\bfseries] at (0,1.5) {Split};
    \foreach \d/\x/\nm/\n/\what in {
        BatVID/1.25/\bat{}/58/{Laboratory $\cdot$ free flight $\cdot$ 1 camera},
        Polar/6.7/\polar{}/21/{7 zoos $\cdot$ 25 cameras},
        GrizzlyVID/12.15/\grizzly{}/43/{Wild $\cdot$ camera traps $\cdot$ 2018--2024}} {
      \node[ov txt, font=\large\bfseries, anchor=west] (nm) at (\x+0.1,4.72) {\nm};
      \node[ov txt, font=\small, anchor=base west] at ([xshift=4pt]nm.base east) {\n{} individuals};
      \node[ov txt, font=\footnotesize] at (\x+0.1,4.3) {\what};
      \foreach \m/\y/\col/\lab in {rgb/3.75/ovRGB/RGB frames, sil/3.0/ovSil/SAM\,2 silhouettes,
                                   pose/2.25/ovPose/DeepLabCut 2D poses} {
        \node[anchor=west, inner sep=0pt] at (\x+0.1,\y) {\csname zimgA@\d_\m\endcsname};
      }
      \pgfmathsetmacro{\g}{5.1*(1-\fone{\d:share:test_query})}
      \fill[ovGrey!25] (\x+0.1,1.33) rectangle (\x+0.1+\g,1.67);
      \fill[ovGrey!90!black] (\x+0.1+\g,1.33) rectangle (\x+5.2,1.67);
      \draw[white, line width=1pt] (\x+0.1+\g,1.31) -- (\x+0.1+\g,1.69);
      \node[ov txt, font=\scriptsize, anchor=center] at (\x+0.1+\g/2,1.5) {Gallery: \textbf{\fone{\d:tracks:train}} tracklets};
      \node[ov txt, font=\scriptsize, text=white, anchor=center] at ({\x+0.1+\g+(5.1-\g)/2},1.5) {Query: \textbf{\fone{\d:tracks:test_query}}};
    }
  \end{tikzpicture}
  \vspace{-2pt}
  
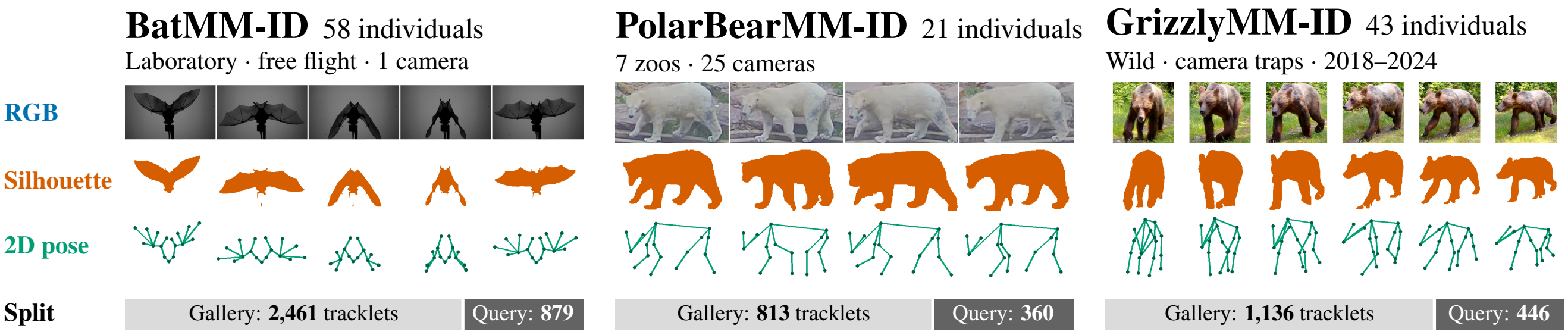
\captionof{figure}{Three video re-ID datasets of bats, polar bears and brown bears with identities annotated by experts. Every tracklet (an animal-centred video) has RGB frames, a silhouette and a 2D pose per frame. The training tracklets form the gallery. The test queries are drawn from another night, other cameras or a later period.}
  \label{fig:overview}
\end{center}
\vspace{4pt}
}]

\begin{abstract}
Re-identifying individual animals is essential for population monitoring and conservation.
It remains challenging for species with few distinctive visual markings.
In human re-identification (re-ID), video improves recognition over single images.
Gait recognition also identifies people from silhouette and pose sequences alone.
Animal re-ID, in contrast, still relies largely on single RGB images.
In this work, we analyse two underexplored opportunities for improving animal re-ID, particularly for species without clear biometric markings.
We first explore whether body shape and movement can identify individual animals without relying on RGB appearance.
This is relevant in wildlife research, where raw footage cannot always be shared due to sensitive species locations, privacy concerns or institutional agreements.
We then ask how much multiple frames can improve identification.
To study both, we introduce \benchmarkname{}, the first cross-species multimodal video re-ID benchmark with aligned RGB, silhouette and 2D pose sequences.
It comprises \bat{} with 58 bats recorded in a controlled laboratory setting, \polar{} with 21 polar bears recorded across seven zoos, and \grizzly{} with 43 brown bears recorded by camera traps in the wild.
We construct the benchmark to require re-identification across recording nights, cameras or time periods.
Our experiments show that silhouettes and 2D poses contain useful identity information across all three species, although wild brown bears remain challenging.
In our controlled experiments on frozen image features, using 16 test frames instead of one improves balanced accuracy by 8.7--16.7 percentage points without retraining.
Explicitly modelling frame order provides little additional benefit.
\benchmarkname{} allows future work to study when additional frames help, how different visual representations contribute to identification and whether motion alone can distinguish individuals.
We will release the shareable datasets, evaluation protocols and code.
\end{abstract}

\section{Introduction}
\label{sec:intro}

Re-identification (re-ID) of individual animals underpins
population monitoring, behavioural research and
conservation~\cite{karanth1998estimation,kuhl2013animal,
schneider2019past,vidal2021perspectives,tuia2022perspectives,beyan2026species}.
Automated animal re-ID has moved from the matching of body
patterns~\cite{arzoumanian2005astronomical,crall2013hotspotter} to general-purpose models and benchmarks
that cover many species~\cite{
cermak2024wildlifedatasets,otarashvili2024multispecies,
adam2025wildlifereid}.
Most approaches identify animals by their appearance in a single
image~\cite{schneider2019past,beyan2026species}.
This can be difficult for species with few distinctive markings, such as
brown bears, which are often distinguished by subtle facial
differences~\cite{clapham2020automated,clapham2022multispecies}.

A distinguishing feature hidden in one frame may be visible in another.
In human re-ID, video benchmarks have made it possible to study what
sequences add over single images~\cite{wang2014person,zheng2016mars,li2019global}.
Each released animal video re-ID dataset covers a single
species~\cite{zuerl2023polarbearvidid,schall2026gorillawatch,chan2026chirp}.
Body shape, movement and markings vary widely across species, so findings
for one species need not hold for another.
No public multi-species benchmark evaluates video-based animal re-ID
across independent encounters.

Collecting video for animal re-ID can require deploying cameras across
recording sessions and verifying the identities of animals seen more than
once. Even when the footage exists, it can be difficult to share:
recordings may reveal sensitive locations~\cite{lindenmayer2017donotpublish},
capture people~\cite{sandbrook2018humanbycatch}, or be subject to
institutional restrictions.
Silhouettes and 2D poses omit scene appearance and may be shareable where
RGB footage is restricted. Both representations are used in human gait
recognition~\cite{chao2021gaitset,teepe2022towards}.
For animals, no common cross-species benchmark tests how well
silhouette and pose sequences support re-ID across independent
encounters.

We introduce \benchmarkname{} (\benchmarkdescription{};
\cref{fig:overview}) to answer two questions.
First, can animals be re-identified from silhouettes or 2D poses alone?
Second, which aspects of video improve performance: the number of frames or
how they are combined?

The benchmark has three datasets.
\bat{} contains 58 bats in laboratory free flight over two nights.
\polar{} contains 21 polar bears filmed by 25 cameras in seven zoos.
\grizzly{} contains 43 wild brown bears filmed by camera traps between 2018 and 2024.
Each sample is a tracklet, an animal-centred video of one animal cropped
from a raw video. Every frame has RGB, a silhouette mask and a 2D pose.
We extract 2D poses with DeepLabCut-based
models~\cite{mathis2018deeplabcut} and silhouette masks with
SAM~2~\cite{ravi2025sam}.
We release identity labels, silhouette masks, 2D poses and the manual
keypoint annotations for all three datasets, and the RGB tracklets where
they can be shared (\cref{sec:datasets}).

Tracklets recorded under similar conditions can share background or lighting
cues that models may exploit instead of cues specific to the
animal~\cite{beery2018recognition,geirhos2020shortcut,
adam2024seaturtleid2022,picek2025animal}.
To reduce this risk, we evaluate across held-out nights, cameras or time
periods (\cref{sec:datasets,sec:protocol}).

We adapt seven published models to answer the first question.
These RGB, silhouette and pose models come mostly from human video
re-ID and gait recognition (\cref{sec:baselines}).
They differ in architecture, pretraining, input and training
procedure.
Comparing them therefore cannot answer the second question.
For that, we train small heads on ten frozen image encoders. We vary one
factor at a time: the number of training or test frames, frame weighting,
and frame order (\cref{fig:heads}, \cref{sec:foundation}).

\noindent
Our contributions are:
\begin{itemize}
    \setlength{\itemsep}{0pt}
    \setlength{\parskip}{0pt}

    \item A benchmark of three datasets from the lab, the zoo and
    the wild. Each has expert-assigned identity labels, 17-keypoint annotations
    and aligned RGB, silhouette and 2D pose sequences. The evaluation splits
    hold out another night, other cameras or a later period.
    We release data, protocols and code
    (\cref{sec:datasets,sec:protocol}).

    \item For the first question, we adapt seven reference models from human
    re-ID and gait recognition.
    They cover every modality in the first cross-species comparison of
    RGB, silhouette and pose re-ID
    (\cref{sec:results-task}).
    We also provide a frozen-feature (FF) baseline, a small head trained
    on frozen image features. It matches or exceeds the task models on
    every dataset and serves as a reference for animal-specific video
    architectures (\cref{sec:results-fm}).

    \item For the second question, we run a controlled transfer study on ten
    frozen image encoders.
    We train heads that differ only in the number of frames or in how the
    frames are combined
    (\cref{sec:results-video,sec:results-order}).
\end{itemize}

\section{Related Work}
\label{sec:related}

\begin{table*}[t]
  \centering
  \caption{Datasets and held-out splits. IDs (q.): identities, with the number queried in the test split in brackets. Cams: cameras. d: recording days (\polar{}: per zoo). Chance: expected BAKS / mAP of a random ranking. Details: \AppSplits{}.}
  \label{tab:datasets}
  \footnotesize
  \setlength{\tabcolsep}{3pt}
  \begin{tabular}{@{}lllrrrrlrrc@{}}
    \toprule
    & & & & & & & & \multicolumn{2}{c}{Train / test} & Chance \\
    \cmidrule(lr){9-10}
    Dataset & Species & Setting & Span & IDs (q.) & Tracklets & Cams & Held out & tracklets & frames & BAKS / mAP \\
    \midrule
    \bat{}     & \textit{Glossophaga mutica} & lab  & 2 nights         & 58 (23) & 6,718 & 1  & night  & 2,461 / 879   & 196k / 70k  & 3.5 / 5.3 \\
    \polar{}   & \textit{Ursus maritimus} & zoo  & 2--7\,d          & 21 (21) & 1,316 & 25 & camera & 813 / 360     & 60k / 27k   & 4.8 / 5.5 \\
    \grizzly{} & \textit{Ursus arctos}    & wild & 2018--2024 (420\,d) & 43 (36) & 1,784 & 2  & time   & 1,136 / 446   & 380k / 146k & 2.8 / 7.9 \\
    \bottomrule
  \end{tabular}
\end{table*}

\begin{table}[t]
  \centering
  \caption{Released animal re-ID datasets with identity-labelled tracklets. IDs: identities, as published; Tracklets: multi-frame samples (recordings, sequences or clips in some sources); n.r.: not reported. R, S, P: re-ID from RGB, silhouettes, 2D poses (\checkmark{} result reported, $\circ$ provided without result, $\times$ not available). Rec.\ sep.: queries come from other recordings than the gallery and training data (\checkmark{} yes, $\times$ no). $^*$\grizzly{} RGB on request.}
  \label{tab:related}
  \scriptsize
  \setlength{\tabcolsep}{1.6pt}
  \begin{tabular}{@{}lllrrcccc@{}}
    \toprule
    Dataset & Species & Setting & IDs & Tracklets & R & S & P & Rec.\ sep. \\
    \midrule
    Schneider \etal~\cite{schneider2018can} & fruit fly & lab & 60 & 180 & \checkmark & $\times$ & $\times$ & \checkmark \\
    AAU Zebrafish~\cite{haurum2020reidentification} & zebrafish & lab & 6 & n.r. & \checkmark & $\times$ & $\times$ & $\times$ \\
    \polaroriginal{}~\cite{zuerl2023polarbearvidid} & polar bear & zoo & 13 & 1,431 & \checkmark & $\times$ & $\times$ & n.r. \\
    FaroPigReID-33~\cite{compte2025housed} & pig & farm & 33 & n.r. & \checkmark & $\circ$ & $\times$ & n.r. \\
    GorillaWatch~\cite{schall2026gorillawatch} & gorilla & wild & 135 & 1,371 & \checkmark & $\times$ & $\times$ & \checkmark \\
    CHIRP~\cite{chan2026chirp} & jay & wild & 183 & 16,190 & \checkmark & $\circ$ & $\circ$ & \checkmark \\
    \midrule
    \benchmarkname{}$^*$ & 3 species & lab/zoo/wild & 122 & 9,818 & \checkmark & \checkmark & \checkmark & \checkmark \\
    \bottomrule
  \end{tabular}
\end{table}

\paragraph{Image-based animal re-ID.}
Animal re-ID has expanded beyond the matching of body markings~\cite{matthe2017comparison,shi2020amur,moskvyak2021robust,nepovinnykh2024norppa} and image datasets of single species~\cite{li2020atrw,korschens2019elpephants,nepovinnykh2022sealid,adam2024seaturtleid2022} or primate faces~\cite{deb2018face}.
Multi-species work includes models such as MegaDescriptor~\cite{cermak2024wildlifedatasets} and MiewID~\cite{otarashvili2024multispecies}, and benchmarks such as WildlifeReID-10k~\cite{adam2025wildlifereid}.
General-purpose image encoders such as DINOv2~\cite{oquab2024dinov2} and BioCLIP~2~\cite{gu2025bioclip2} are trained without identity labels.
WildFusion fuses the similarity scores of such models with local matching~\cite{cermak2025wildfusion}.
These methods identify animals from RGB appearance, mostly in individual images.
Some image datasets were recorded as video but are released as single frames~\cite{li2020atrw}.

\paragraph{Video-based animal re-ID.}
We call a dataset video-based if it releases identity-labelled tracklets (\cref{tab:related}).
Fruit flies~\cite{schneider2018can} and zebrafish~\cite{haurum2020reidentification} were filmed in the lab and pigs on a farm~\cite{compte2025housed}.
The methods applied to such tracklets differ in how they combine the frames.
In \polaroriginal{}, median-pooled frame features outperform single-image features from the same encoder~\cite{zuerl2023polarbearvidid}.
RoVF recurrently aggregates DINOv2 features from masked frames of polar bears and meerkats~\cite{rogers2026recurrence}.
HST-former uses a hierarchical spatio-temporal transformer~\cite{zhang2026hstformer}.
GorillaWatch compares simple and learned aggregation of a fixed, fine-tuned image backbone with video architectures~\cite{schall2026gorillawatch}.
Cattle have also been identified from RGB sequences~\cite{qiao2021automated}.
Other work identifies primates from faces in video~\cite{schofield2019chimpanzee,brookes2020dataset}.

\paragraph{Identity beyond RGB appearance.}
Shape and posture have mostly been tested for animal re-ID on farmed cattle.
Okura~\etal identify cows from depth silhouettes~\cite{okura2019rgbd}.
Another study fuses gait features with coat patterns~\cite{chen2026multimodal}.
Menezes~\etal identify cows from distances between anatomical keypoints~\cite{menezes2025color}.
AnimalGaitNet identifies cattle and tigers from silhouette sequences~\cite{chen2026animal}.
For giant pandas, ReconGait uses segmented RGB~\cite{min2024recongait}.
PandaGait fuses segmented RGB with 2D pose. Pose alone reaches about half the Rank-1 accuracy of segmented RGB~\cite{min2026pandagait}.
In image re-ID of tigers, manta rays and cattle, pose mostly guides RGB features~\cite{li2020atrw,liu2019part,moskvyak2020landmark,liu2025hanwooreid}.
CHIRP pairs re-ID clips of wild Siberian jays with predicted masks and poses, but reports RGB and leg-ring baselines only~\cite{chan2026chirp}.

\paragraph{Evaluation across recording events.}
Tracklets from the same recording event share background, lighting and location, which models can match instead of the animal~\cite{geirhos2020shortcut,beery2018recognition,picek2025animal}.
On the timestamped datasets of WildlifeReID-10k, the balanced accuracy of MiewID drops from 81.5\,\% with random image splits to 69.2\,\% with time-aware splits~\cite{adam2025wildlifereid}.
Animal video studies differ in whether they separate recording events (\cref{tab:related}).
Some take queries from other dates, days, videos or encounters than the gallery~\cite{schneider2018can,menezes2025color,chan2026chirp,schall2026gorillawatch}.

Overall, our work is closest to \polaroriginal{}, GorillaWatch and CHIRP~\cite{zuerl2023polarbearvidid,schall2026gorillawatch,chan2026chirp}.
The \benchmarkname{} dataset enhances these existing datasets and others listed in \cref{tab:related} in three key ways:
(1)~It provides RGB, silhouettes and 2D poses for the same tracklets and reports re-ID from each for direct comparison. Earlier silhouette and pose datasets with re-ID results are at most partly public.
(2)~It covers three species from the lab, the zoo and the wild. Each earlier dataset covers one (\cref{tab:related}). Every split holds out recordings.
(3)~Its frozen-feature protocol tests how the number of frames and their aggregation affect re-ID performance.

\section{Benchmark}
\label{sec:benchmark}

\subsection{Datasets}
\label{sec:datasets}

The three datasets differ in species, environment, camera setup and the time between two sightings of an animal (\cref{tab:datasets,fig:overview}).

\paragraph{\bat{}} contains \textit{Glossophaga mutica} filmed top-down in a laboratory, in free flight to an artificial nectar blossom. Light from below shows the pattern of the wing membrane.
Several experienced biologists identified the bats independently, and a match was kept only where they agreed.
The recordings span two nights, and the identities are matched across both.

\paragraph{\polar{}} contains \textit{Ursus maritimus} recorded in seven European zoos. Filming used DSLR cameras on tripods and existing enclosure cameras over two to seven consecutive days per zoo.
It extends the public \polaroriginal{} dataset~\cite{zuerl2023polarbearvidid}, which has 13 bears from six zoos, with recordings of eight further bears. We keep only tracklets with visible movement.
Identities were annotated by an expert familiar with the animals of each zoo.

\paragraph{\grizzly{}} contains wild \textit{Ursus arctos} filmed by camera traps at two locations in British Columbia on 420 recording days between April 2018 and October 2024. Viewpoint, illumination, background and behaviour vary naturally.
An experienced field expert annotated the identities and excluded every tracklet whose identity was uncertain. Some identities were confirmed in the other camera's view.

\paragraph{Silhouettes and poses.}
An experienced biologist annotated 17 keypoints on a subset of the frames (10 frames per bat, 20 per polar bear and 10 per grizzly bear and camera). We chose these frames by $k$-means clustering to make the subset as diverse as possible. The biologist reviewed every annotation twice. We compare several DeepLabCut~\cite{mathis2018deeplabcut} model families on these labels by four-fold cross-validation. On held-out folds, the best model reaches a keypoint mAP~\cite{lin2014microsoft} of 90.8\,\% on \bat{}, 82.8\,\% on \polar{} and 81.0\,\% on \grizzly{}. This model is retrained on all labelled frames (keypoints only, no identities) and predicts the keypoints in every frame. SAM~2~\cite{ravi2025sam} then segments each frame's silhouette from these keypoints, so pose errors can carry over (\AppData{}).
We release identity labels, splits, silhouettes, poses and the manual keypoint annotations of all datasets and the RGB of \bat{} and \polar{}. The RGB tracklets of \grizzly{} are available on request.

\begin{table*}[t]
  \centering
  \caption{The seven task-specific baselines, each trained on every dataset with the training settings of its original paper. $T$: frames per tracklet at train / test (all: the whole tracklet). CE: cross-entropy; SupCon: supervised contrastive loss. Details: \AppModels{}.}
  \label{tab:baselines}
  \footnotesize
  \setlength{\tabcolsep}{6pt}
  \begin{tabular}{@{}llllllc@{}}
    \toprule
    Modality & Model & Architecture & Initialisation & Loss & $T$ & Input \\
    \midrule
    \multirow{3}{*}{RGB}
      & MiewID~\cite{otarashvili2024multispecies} & EfficientNetV2-M~\cite{tan2021efficientnetv2} & MiewID & ArcFace~\cite{deng2019arcface} & 1 / 8 & $440{\times}440$ \\
      & PiT~\cite{zang2022multidirection} & ViT-B~\cite{dosovitskiy2021image} & ImageNet~\cite{deng2009imagenet} & CE + triplet~\cite{hermans2017defense} & 8 / 8 & $256{\times}128$ \\
      & GLTR~\cite{li2019global} & ResNet-50~\cite{he2016deep} & ImageNet & CE & 16 / all & $256{\times}128$ \\
    \midrule
    \multirow{2}{*}{Silhouette}
      & GaitSet~\cite{chao2021gaitset} & Set-based CNN & scratch & Triplet & 30 / all & $64{\times}44$ \\
      & DeepGaitV2~\cite{fan2025opengait} & Residual CNN (pseudo-3D) & scratch & Triplet + CE & 30 / all & $64{\times}44$ \\
    \midrule
    \multirow{2}{*}{Pose}
      & GaitGraph2~\cite{teepe2022towards} & Graph CNN~\cite{song2020stronger} & scratch & SupCon~\cite{khosla2020supervised} & 60 / 60 & 17 joints \\
      & DSTFormer~\cite{zhu2023motionbert} & Transformer & scratch & SupCon + CE & 60 / 60 & 17 joints \\
    \bottomrule
  \end{tabular}
\end{table*}

\subsection{Held-out protocol}
\label{sec:protocol}

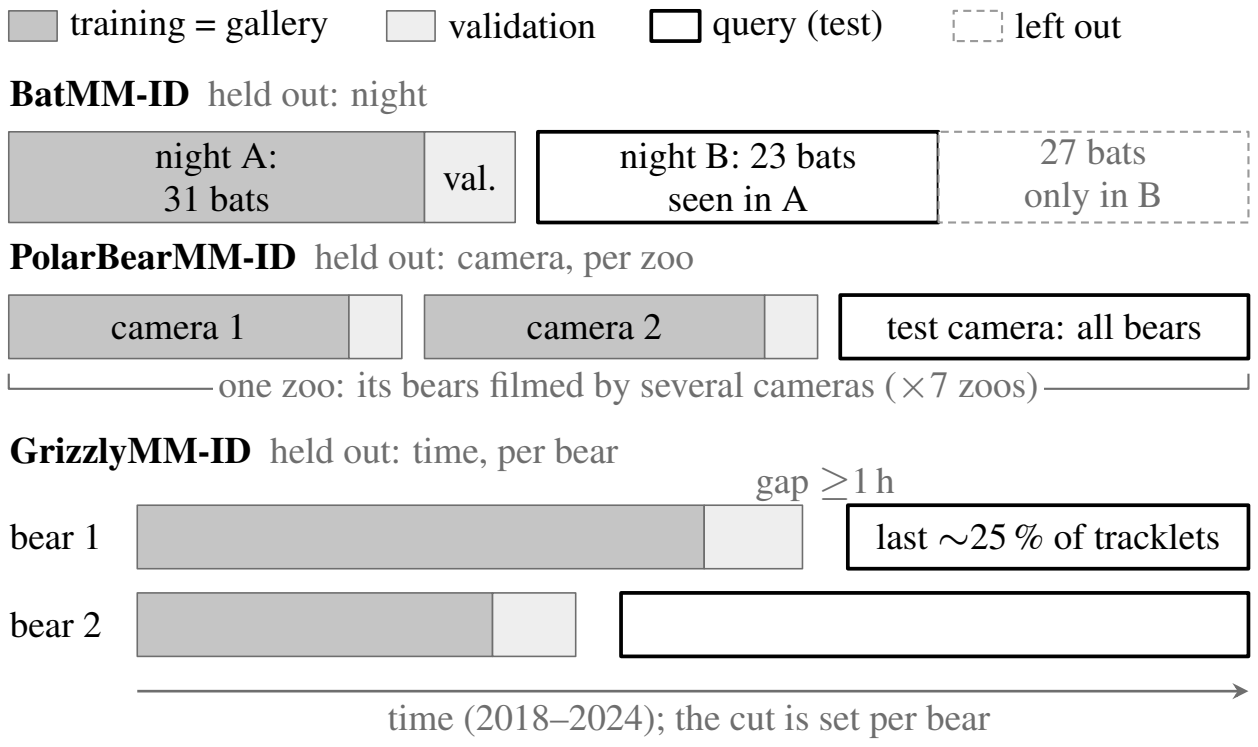
\begin{figure}[t]
  \centering
  \begin{tikzpicture}[x=1cm, y=1cm, font=\scriptsize, line join=round,
      tr/.style={fill=ovGrey!40, draw=ovGrey, line width=0.3pt},
      va/.style={fill=ovGrey!12, draw=ovGrey, line width=0.3pt},
      qu/.style={fill=white, draw=black, line width=0.7pt},
      lo/.style={fill=white, draw=ovGrey!70, dash pattern=on 1.5pt off 1pt, line width=0.4pt},
      hd/.style={anchor=west, inner sep=0pt},
      tx/.style={inner sep=0pt, font=\scriptsize, align=center},
    ]
    \foreach \x/\s/\t in {0/tr/{training = gallery}, 2.5/va/{validation}, 4.25/qu/{query (test)}, 6.25/lo/{left out}} {
      \draw[\s] (\x,5.25) rectangle ++(0.32,0.2);
      \node[hd] at (\x+0.4,5.35) {\t};}
    \node[hd] at (0,4.88) {\textbf{\bat{}}\enspace\textcolor{ovGrey}{held out: night}};
    \draw[tr] (0,4.05) rectangle (2.75,4.65);  \node[tx] at (1.375,4.35) {night A:\\31 bats};
    \draw[va] (2.75,4.05) rectangle (3.35,4.65); \node[tx] at (3.05,4.35) {val.};
    \draw[qu] (3.5,4.05) rectangle (6.15,4.65); \node[tx] at (4.825,4.35) {night B: 23 bats\\seen in A};
    \draw[lo] (6.15,4.05) rectangle (8.2,4.65); \node[tx, text=ovGrey] at (7.175,4.35) {27 bats\\only in B};
    \node[hd] at (0,3.8) {\textbf{\polar{}}\enspace\textcolor{ovGrey}{held out: camera, per zoo}};
    \draw[tr] (0,3.15) rectangle (2.25,3.57);    \node[tx] at (1.125,3.36) {camera 1};
    \draw[va] (2.25,3.15) rectangle (2.6,3.57);
    \draw[tr] (2.75,3.15) rectangle (5.0,3.57);  \node[tx] at (3.875,3.36) {camera 2};
    \draw[va] (5.0,3.15) rectangle (5.35,3.57);
    \draw[qu] (5.5,3.15) rectangle (8.2,3.57);   \node[tx] at (6.85,3.36) {test camera: all bears};
    \draw[ovGrey, line width=0.4pt] (0,3.05) -- (0,2.95) -- (8.2,2.95) -- (8.2,3.05);
    \node[tx, text=ovGrey, fill=white, inner sep=1pt] at (4.1,2.95) {one zoo: its bears filmed by several cameras (${\times}$7 zoos)};
    \node[hd] at (0,2.52) {\textbf{\grizzly{}}\enspace\textcolor{ovGrey}{held out: time, per bear}};
    \node[tx, anchor=west] at (0,1.97) {bear 1};
    \draw[tr] (0.85,1.76) rectangle (4.6,2.18);
    \draw[va] (4.6,1.76) rectangle (5.25,2.18);
    \draw[qu] (5.55,1.76) rectangle (8.2,2.18); \node[tx] at (6.875,1.97) {last ${\sim}$25\,\% of tracklets};
    \node[tx, anchor=west] at (0,1.39) {bear 2};
    \draw[tr] (0.85,1.18) rectangle (3.2,1.6);
    \draw[va] (3.2,1.18) rectangle (3.75,1.6);
    \draw[qu] (4.05,1.18) rectangle (8.2,1.6);
    \node[tx, text=ovGrey, anchor=south] at (5.4,2.2) {gap ${\geq}$1\,h};
    \draw[-{Stealth[length=3pt,width=3pt]}, ovGrey, line width=0.5pt] (0.85,0.95) -- (8.2,0.95);
    \node[tx, text=ovGrey, anchor=north] at (4.5,0.87) {time (2018--2024); the cut is set per bear};
  \end{tikzpicture}
  \caption{Splits per dataset (schematic, not to scale).}
  \label{fig:splits}
\end{figure}

In each dataset, the training split is the gallery. Every test tracklet is a query, ranked once against the gallery (\cref{fig:splits}). The task is closed-set.
We select checkpoints and hyperparameters on a validation split of about 15\,\% of each queried animal's non-test tracklets. Animals with too few such tracklets have no validation tracklets.

\paragraph{Splits.}
Tracklets of one recording event share background, light and the animal's appearance on that day (\eg wet fur). A random split would therefore reward matching the event, not the animal. Instead, we split each dataset by a recording condition.
On \bat{}, we split by night: night A is the training split and night B the test split. Of the 58 bats, 31 were recorded in night A. Of these, 23 appear again in night B and are queried, while the other 8 remain in the gallery as distractors. The 27 bats recorded only in night B are not used.
On \polar{}, we split by camera, because each zoo was filmed on only a few consecutive days but by several cameras. In each zoo, the test split is the group of cameras whose share of that zoo's tracklets is closest to a quarter.
On \grizzly{}, we split by time: about the last quarter of each bear's tracklets forms the test split, with the cut moved to a session boundary. Every query was recorded at least one hour after the bear's last training tracklet, and the median gap is 406 days. Seven bears were recorded in a single session and remain in the gallery as distractors.
One shortcut remains on \polar{}: each bear was recorded at only one zoo, and the held-out cameras stand in the same zoos as the gallery cameras. A model that recognised only the zoo and guessed uniformly among its bears would reach a BAKS of 33.33 (chance 4.76). We therefore also rank within the zoo (\cref{sec:results-task}).

\paragraph{Metrics.}
The test sets are unbalanced: on \bat{}, two bats account for 61\,\% of the 879 queries. Metrics averaged over queries, such as Rank-1 and mAP, would therefore mostly measure a few animals.
Our primary metric is thus BAKS, the balanced accuracy on known samples~\cite{adam2025wildlifereid}, which averages the Rank-1 accuracy per identity:
\begin{equation}
  \mathrm{BAKS} = \frac{1}{|\mathcal{I}|} \sum_{i \in \mathcal{I}} \frac{1}{|Q_i|} \sum_{q \in Q_i} \mathbf{1}\left[\hat{y}_q = i\right],
\end{equation}
where $\mathcal{I}$ is the set of queried identities, $Q_i$ the set of queries of identity $i$, and $\hat{y}_q$ the identity ranked first for query $q$. The indicator $\mathbf{1}[\cdot]$ is 1 if the prediction is correct and 0 otherwise.
We also report mAP and Rank-1. We report every metric alongside its chance level, which is its expected value under a random ranking of the gallery (\cref{tab:datasets}, \AppSplits{}).

\section{Models}
\label{sec:models}

We use two sets of models.
First, we adapt seven published models to our three datasets and train each on RGB, silhouettes or 2D poses. These task models provide baselines for each modality and show whether silhouettes or 2D poses alone are enough to identify the animals in our datasets (\cref{sec:baselines,sec:results-task}).
Second, we train small heads on frozen image encoders to combine frame features into a single embedding per tracklet. We vary the number of frames and the aggregation method to measure the effect of each on re-ID performance (\cref{sec:foundation}).

\subsection{Task-specific baselines}
\label{sec:baselines}

We adapt seven published models and train each on every dataset with the training settings of its original paper (\cref{tab:baselines}).
The models were developed for three tasks: animal re-ID on images across species (MiewID~\cite{otarashvili2024multispecies}), person re-ID on video (PiT~\cite{zang2022multidirection}, GLTR~\cite{li2019global}), and gait recognition from silhouettes (GaitSet~\cite{chao2021gaitset}, DeepGaitV2~\cite{fan2025opengait}) or poses (GaitGraph2~\cite{teepe2022towards}). Only the RGB models are pretrained.
DSTFormer is the backbone of MotionBERT~\cite{zhu2023motionbert} and has no re-ID objective. We add a supervised contrastive (SupCon) and a cross-entropy (CE) loss on its embedding and train it from scratch, because its pretrained human joints differ from the animals' joints.
All detailed settings are in \AppModels{}.

\subsection{Heads on frozen image encoders}
\label{sec:foundation}

\begin{table}[!tb]
  \centering
  \caption{The frozen encoders. The ten image encoders embed each frame separately. The four video encoders embed 16 frames at once (InternVideo2: 8). Data: pretraining dataset. Res.: input resolution. EffNetV2: EfficientNetV2~\cite{tan2021efficientnetv2}. K-Mash: the video mix of InternVideo2's first stage. $^{\ast}$The released msv3 weights; the paper~\cite{otarashvili2024multispecies} reports 49 species. Feature dimensions: \AppModels{}.}
  \label{tab:encoders}
  \footnotesize
  \setlength{\tabcolsep}{4pt}
  \begin{tabular}{@{}lllr@{}}
    \toprule
    Encoder & Backbone & Data & Res. \\
    \midrule
    \multicolumn{4}{@{}l}{\textit{Supervised}} \\
    ResNet-50~\cite{he2016deep} & ResNet-50 & ImageNet-1k~\cite{deng2009imagenet} & 224 \\
    ViT-L~\cite{dosovitskiy2021image,steiner2022how} & ViT-L/16 & ImageNet-21k & 224 \\
    \midrule
    \multicolumn{4}{@{}l}{\textit{Self-supervised}} \\
    DINOv2-L~\cite{oquab2024dinov2} & ViT-L/14 & LVD-142M & 224 \\
    DINOv3-L~\cite{simeoni2025dinov3} & ViT-L/16 & LVD-1689M & 224 \\
    DINOv3-H+~\cite{simeoni2025dinov3} & ViT-H+/16 & LVD-1689M & 224 \\
    I-JEPA-H~\cite{assran2023self} & ViT-H/14 & ImageNet-1k & 224 \\
    \midrule
    \multicolumn{4}{@{}l}{\textit{Vision--language}} \\
    SigLIP 2-L~\cite{tschannen2025siglip2} & ViT-L/16 & WebLI & 256 \\
    BioCLIP 2~\cite{gu2025bioclip2} & ViT-L/14 & TreeOfLife-200M & 224 \\
    \midrule
    \multicolumn{4}{@{}l}{\textit{Animal re-ID}} \\
    MegaDescriptor-L~\cite{cermak2024wildlifedatasets} & Swin-L~\cite{liu2021swin} & wildlife re-ID datasets & 384 \\
    MiewID~\cite{otarashvili2024multispecies} & EffNetV2-M & 64 species$^{\ast}$ & 440 \\
    \midrule
    \multicolumn{4}{@{}l}{\textit{Video}} \\
    V-JEPA 2-L~\cite{assran2025vjepa2} & ViT-L/16 & VideoMix22M & 256 \\
    V-JEPA 2-g~\cite{assran2025vjepa2} & ViT-g/16 & VideoMix22M & 256 \\
    VideoMAE-L~\cite{tong2022videomae} & ViT-L/16 & Kinetics-400~\cite{kay2017kinetics} & 224 \\
    InternVideo2-1B~\cite{wang2024internvideo2} & ViT-1B/14 & K-Mash & 224 \\
    \bottomrule
  \end{tabular}
\end{table}

The task models differ in architecture, pretraining and input, making it difficult to isolate the effect of video. To answer the second question, we therefore keep an image encoder frozen and train small heads on its frame features. The heads differ in one factor at a time: the number of test frames, the number of training frames, frame weighting or frame order.
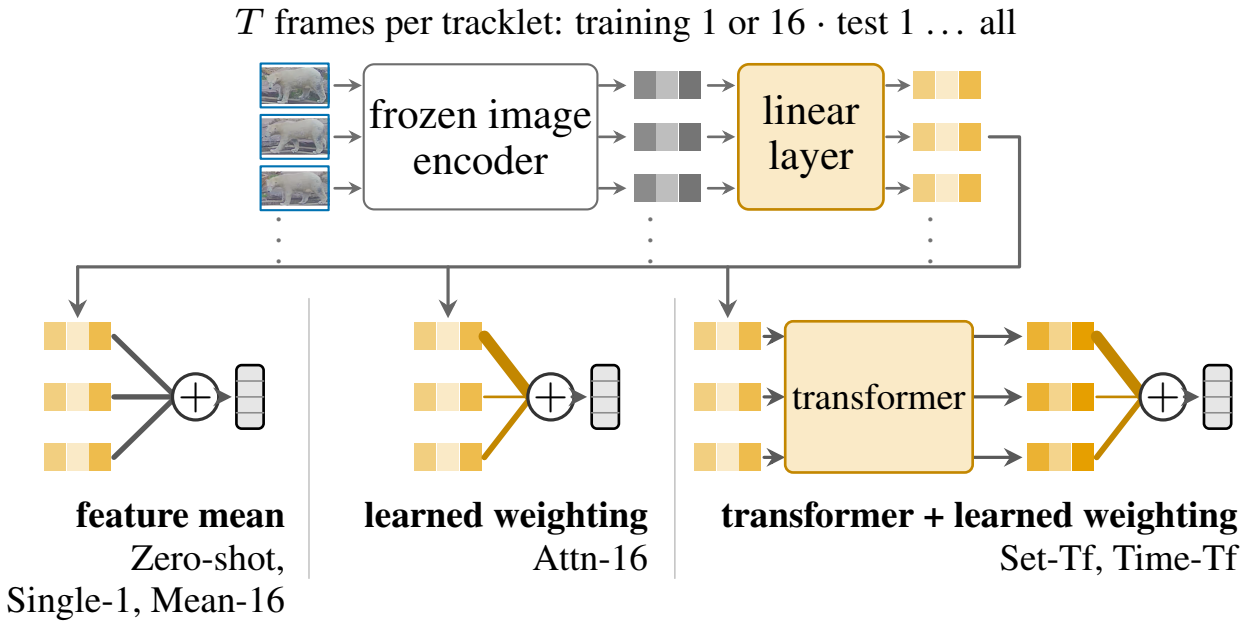
\begin{figure}[t]
  \centering
  \newcommand{\hfr}[2]{\foreach \k/\s in {0/80,1/45,2/95} {\fill[ovGrey!\s] ({#1+\k*0.15},{#2-0.09}) rectangle ++(0.14,0.18);}}
  \newcommand{\hft}[3]{\ifnum#3=0 \foreach \k/\s in {0/50,1/22,2/70} {\fill[hdF!\s] ({#1+\k*0.15},{#2-0.09}) rectangle ++(0.14,0.18);}%
    \else \foreach \k/\s in {0/80,1/45,2/100} {\fill[hdF!\s] ({#1+\k*0.15},{#2-0.09}) rectangle ++(0.14,0.18);}\fi}
  \newcommand{\hemb}[2]{\filldraw[draw=black, fill=black!10, line width=0.5pt, rounded corners=1pt] ({#1},{#2-0.21}) rectangle ++(0.18,0.42);%
    \foreach \k in {1,2,3} {\draw[black!45, line width=0.3pt] ({#1},{#2-0.21+\k*0.105}) -- ++(0.18,0);}}
  \newcommand{\hatt}[2]{%
    \foreach \y in {\ya,\yb,\yc} {\hft{#1}{\y}{#2}}
    \foreach \y/\w in {\ya/2.2, \yb/0.5, \yc/1.1} {\draw[draw=hT, line width=\w pt] ({#1+0.46},\y) -- ({#1+0.77},\yb);}
    \node[hsum] at ({#1+0.9},\yb) {$+$};
    \draw[harr] ({#1+1.04},\yb) -- ({#1+1.14},\yb);
    \hemb{#1+1.17}{\yb}}
  \newcommand{\hmini}[2]{\foreach \k/\s in {0/80,1/45,2/95} {\fill[ovGrey!\s] ({#1+\k*0.09},{#2-0.05}) rectangle ++(0.085,0.1);}}
  \usetikzlibrary{decorations.pathreplacing}%
  \colorlet{hT}{hdF!85!black}\colorlet{hX}{hdF!70!black}%
  \begin{tikzpicture}[ov, font=\footnotesize,
      hsum/.style={circle, draw=black!80, fill=white, line width=0.6pt, inner sep=0pt, minimum size=0.28cm, font=\footnotesize},
      htr/.style={draw=hT, fill=hdF!22, line width=0.5pt, rounded corners=1.5pt, inner sep=1pt, font=\scriptsize},
      harr/.style={draw=black!65, line width=0.6pt, -{Stealth[length=3.5pt,width=3.5pt]}},
      hcon/.style={draw=black!65, line width=0.5pt},
      hdot/.style={draw=hT, line width=0.6pt, dash pattern=on 0.6pt off 1.4pt}]
    \def\ya{1.6}\def\yb{1.2}\def\yc{0.8}
    \def\ta{3.26}\def\tb{2.92}\def\tc{2.58}
    \begin{scope}[shift={(1.45,0)}] %
    \node[anchor=base west, inner sep=0pt, font=\scriptsize] at (0.1,3.6) {$T$ frames per tracklet: training 1 or 16 $\cdot$ test 1 \dots\ all};
    \foreach \y/\t in {\ta/0,\tb/2,\tc/4} {
      \node[anchor=west, inner sep=0pt] at (0.28,\y) {\csname zimgB@\t\endcsname};
      \draw[ovRGB, line width=0.4pt] (0.28,\y-0.145) rectangle ++(0.45,0.29);
      \draw[ov stp] (0.77,\y) -- (0.95,\y);
      \draw[ov stp] (2.52,\y) -- (2.7,\y);
      \hfr{2.75}{\y}
      \draw[ov stp] (3.24,\y) -- (3.42,\y);
      \draw[ov stp] (4.42,\y) -- (4.58,\y);
      \hft{4.6}{\y}{0}}
    \foreach \x in {0.40,2.86,4.71} \node[inner sep=0pt, font=\scriptsize, text=black!55] at (\x,2.34) {$\vdots$};
    \node[draw=ovGrey, rounded corners=2pt, minimum width=1.52cm, minimum height=0.96cm, inner sep=1pt, align=center] at (1.735,\tb) {frozen image\\[-1pt]encoder};
    \node[draw=hT, fill=hdF!22, line width=0.5pt, rounded corners=2pt, minimum width=0.96cm, minimum height=0.96cm, inner sep=1pt, align=center]
      at (3.92,\tb) {linear\\[-1pt]layer};
    \end{scope}
    \draw[hcon, draw=black!60, line width=0.6pt] (6.55,\tb) -- (6.75,\tb) -- (6.75,2.06) -- (0.52,2.06);
    \foreach \x in {0.52,2.97,4.82} \draw[harr, draw=black!60] (\x,2.06) -- (\x,\ya+0.12);
    \foreach \x/\t/\h in {1.9/feature mean/{Zero-shot,\\Single-1, Mean-16}, 4.3/learned weighting/Attn-16, 8.2/transformer + learned weighting/{Set-Tf, Time-Tf}} {
      \node[anchor=base east, inner sep=0pt, font=\scriptsize\bfseries] at (\x,0.34) {\t};
      \node[anchor=north east, inner sep=0pt, font=\scriptsize, align=right] at (\x,0.23) {\h};}
    \foreach \x in {2.05,4.47} \draw[ovGrey!40, line width=0.3pt] (\x,0.0) -- (\x,1.85);
    \foreach \y in {\ya,\yb,\yc} {\hft{0.3}{\y}{0} \draw[draw=black!65, line width=1pt] (0.76,\y) -- (1.17,\yb);}
    \node[hsum] (s0) at (1.3,\yb) {$+$};
    \draw[harr] (s0.east) -- (1.54,\yb);
    \hemb{1.57}{\yb}
    \hatt{2.75}{0}
    \def\px{4.6}
    \foreach \y in {\ya,\yb,\yc} {\hft{\px+0.0}{\y}{0}
      \draw[harr] (\px+0.46,\y) -- (\px+0.6,\y);
      \draw[harr] (\px+1.84,\y) -- (\px+2.17,\y);}
    \node[htr, minimum width=1.24cm, minimum height=1.0cm, font=\scriptsize] at (\px+1.22,\yb) {transformer};
    \hatt{\px+2.2}{1}
  \end{tikzpicture}
  \caption{Heads on frozen features. Grey: feature mean (equal lines); orange: learned weighting (line width: the weight of each frame); Set-Tf, Time-Tf: transformer before the weighting, Time-Tf with each frame's time. Single-1 trains on one frame, the others on 16.}
  \label{fig:heads}
\end{figure}

\paragraph{Pipeline.}
Each head embeds a tracklet in four steps (\cref{fig:heads}).
(1)~\emph{Frame sampling}: since tracklets vary in length, we sample a fixed number of frames $T$ from each. We divide the tracklet into $T$ equal segments and select one frame per segment~\cite{wang2016temporal}. The sampled frames therefore cover the entire tracklet. During training, we randomly sample one frame per segment in each epoch for augmentation. At test time, we use the centre frame of each segment to obtain reproducible results.
(2)~\emph{Encoding}: a frozen image encoder embeds each frame. We use ten encoders (\cref{tab:encoders}).
(3)~\emph{Projection}: a trained linear layer maps each frame feature to 512 dimensions.
(4)~\emph{Pooling}: the projected frames are combined into one tracklet embedding.

\paragraph{Heads.}
The heads differ in the number of training frames and in the pooling step.
Single-1 is trained on one frame per tracklet, all other heads on 16.
Single-1 and Mean-16 take the mean of the frames.
Attn-16 replaces the mean by a weighted sum. It uses a simplified form of multi-head attention pooling~\cite{lee2019set} with one learned query vector $q$ shared by all tracklets.
For the projected frames $x_1,\dots,x_T$, each of the $H{=}8$ attention heads computes one weight per frame,
\begin{equation}
  \alpha_{h,t} = \frac{\exp(s_{h,t})}{\sum_{t'=1}^{T}\exp(s_{h,t'})}, \quad
  s_{h,t} = \frac{(W^{Q}_{h} q)^{\top} W^{K}_{h} x_t}{\sqrt{d_h}},
  \label{eq:attn-weights}
\end{equation}
and the tracklet embedding is the weighted sum of the frames in every head:
\begin{equation}
  z = W^{O}\Big[\,\sum_{t}\alpha_{1,t}\, W^{V}_{1} x_t \;;\; \dots \;;\; \sum_{t}\alpha_{H,t}\, W^{V}_{H} x_t\Big].
  \label{eq:attn-pool}
\end{equation}
Here $W^{Q}_{h}$, $W^{K}_{h}$, $W^{V}_{h}$ and $W^{O}$ are learned projections, $d_h$ is the width of one head, and $[\,\cdot\,;\,\cdot\,]$ is concatenation (biases and a final layer normalisation are omitted).
Setting every $\alpha_{h,t}$ to $1/T$ gives the equal-weights variant that we use as a control.
Set-Tf adds a two-layer transformer without positions before this pooling. Time-Tf is Set-Tf with a sinusoidal encoding of the relative position $\tau_t\in[0,1]$ of each frame.
Additionally, we evaluate the encoder features without a trained head (Zero-shot).
All heads use ArcFace~\cite{deng2019arcface}, AdamW~\cite{loshchilov2019decoupled} and a cosine schedule~\cite{loshchilov2017sgdr} (\AppModels{}). Set-Tf and Time-Tf are trained on the four strongest encoders.
The \emph{FF baseline} (frozen-feature baseline) is the encoder and head chosen per dataset on validation among Single-1, Mean-16 and Attn-16 of the ten encoders.
To also cover encoders that take a video as input, we train mean and attention heads on the frozen features of four video encoders (\cref{tab:encoders}). Each of them embeds the sampled frames as one clip.

\section{Experiments}
\label{sec:experiments}

\paragraph{Training and selection.}
Each task model is trained with the settings of its original paper on one NVIDIA A100 or B200 GPU, without tuning per dataset. Our datasets have far fewer training tracklets than the original ones, so we use smaller batches and fixed epoch budgets.
For each head, we search a small grid of learning rate and weight decay. This search matters little: with the default values, the mean over the ten encoders changes by at most 1.9 BAKS per head and dataset (\AppModels{}).
We select each model's checkpoint and grid point by validation $(\mathrm{mAP}+\text{Rank-1})/2$ and score it once on test queries.
The FF baseline is the encoder and head with the best validation score. For reference, we also report the best combination on test, which is an oracle upper bound.
Every model is trained with three seeds, and we report the mean and the standard deviation. We run each head's grid with the first seed and train two more seeds at the selected point. Time-Tf uses the learning rate and weight decay selected for Set-Tf, so that the two heads differ only in the time encoding.

\paragraph{Comparisons.}
We compare Zero-shot, Single-1 and the FF baseline with the task models.
To answer the second question, we compare heads that differ in one factor (\cref{fig:factors}).
For \emph{more test frames}, we score every head on one to all frames of the query and gallery tracklets, without retraining.
For \emph{more training frames}, we compare Mean-16 with Single-1 at equal test $T$.
For \emph{frame weighting}, we compare Attn-16 with Mean-16 and with itself under equal weights.
For \emph{frame order}, we compare Time-Tf with Set-Tf and with itself on shuffled test frames.
Finally, we compare the mean and attention heads on the video encoders with the same heads on the image encoders.
Each of these comparisons is between two variants that share the encoders, the seeds and the test animals. We report their difference in BAKS and mAP. For each seed, we average the difference over the ten encoders (four for Set-Tf and Time-Tf), and we give the mean and the standard deviation over the three seeds.

\section{Results}
\label{sec:results}

We first test whether animals can be re-identified without RGB (\cref{sec:results-task}). We then compare the task models with frozen image encoders (\cref{sec:results-fm}) and study which aspects of video improve performance (\cref{sec:results-video}). All scores are BAKS on the held-out test queries unless stated.

\begin{table}[!tb]
  \centering
  \caption{Held-out results (\%) of the task models and the frozen encoders. Task models and trained heads: mean \sd{sd} over three seeds. Bold: best per column. Best zero-shot: the encoder with the highest test BAKS without a trained head. FF baseline: encoder and head chosen on validation. The two italic rows show, for reference, the best of all combinations we evaluated (an oracle upper bound, not a selected model). Details and Rank-1: \AppQone{}.}
  \label{tab:main}
  \footnotesize
  \setlength{\tabcolsep}{2pt}
  \resizebox{\columnwidth}{!}{\begin{tabular}{@{}lrrrrrr@{}}
\toprule
& \multicolumn{2}{c}{\bat{}} & \multicolumn{2}{c}{\polar{}} & \multicolumn{2}{c}{\grizzly{}} \\
\cmidrule(lr){2-3} \cmidrule(lr){4-5} \cmidrule(l){6-7}
Model & BAKS & mAP & BAKS & mAP & BAKS & mAP \\
\midrule
\textit{Chance} & \textit{3.5} & \textit{5.3} & \textit{4.8} & \textit{5.5} & \textit{2.8} & \textit{7.9} \\ %
\midrule
\multicolumn{7}{@{}l}{\textit{RGB}} \\
MiewID~\cite{otarashvili2024multispecies} & 83.5\sd{1.7} & 84.5\sd{2.5} & 65.7\sd{3.8} & 64.4\sd{3.4} & 34.9\sd{0.5} & 44.4\sd{0.3} \\ %
PiT~\cite{zang2022multidirection} & 57.4\sd{6.7} & 73.7\sd{6.2} & 67.0\sd{3.8} & 70.0\sd{2.3} & 28.6\sd{3.3} & 44.0\sd{2.4} \\ %
GLTR~\cite{li2019global} & 53.6\sd{2.8} & 76.5\sd{7.3} & 60.7\sd{2.3} & 62.3\sd{4.6} & 19.5\sd{1.0} & 27.8\sd{1.2} \\ %
\midrule
\multicolumn{7}{@{}l}{\textit{Silhouette}} \\
GaitSet~\cite{chao2021gaitset} & 70.3\sd{3.6} & 81.9\sd{2.0} & 32.0\sd{2.9} & 35.5\sd{1.3} & 20.4\sd{1.4} & 27.4\sd{2.3} \\ %
DeepGaitV2~\cite{fan2025opengait} & 69.8\sd{3.4} & 68.3\sd{2.0} & 43.1\sd{2.5} & 35.3\sd{0.3} & 21.7\sd{1.2} & 27.9\sd{1.2} \\ %
\midrule
\multicolumn{7}{@{}l}{\textit{Pose}} \\
GaitGraph2~\cite{teepe2022towards} & 48.2\sd{14.6} & 26.9\sd{2.8} & 36.8\sd{0.5} & 21.9\sd{2.2} & 12.1\sd{1.7} & 13.5\sd{0.6} \\ %
DSTFormer~\cite{zhu2023motionbert} & 20.0\sd{4.5} & 18.7\sd{2.2} & 17.2\sd{3.1} & 18.3\sd{1.5} & 9.6\sd{1.7} & 14.5\sd{0.4} \\ %
\midrule
\multicolumn{7}{@{}l}{\textit{Frozen foundation encoder}} \\
Best zero-shot & 32.1 & 11.6 & 61.5 & 28.2 & 27.1 & 12.7 \\ %
Mean-16, mean of 10 enc. & 48.5 & 47.9 & 69.4 & 62.5 & 38.2 & 40.3 \\ %
FF baseline & \textbf{88.1}\sd{2.2} & \textbf{90.8}\sd{1.6} & \textbf{80.8}\sd{0.5} & \textbf{71.2}\sd{1.0} & \textbf{56.6}\sd{1.5} & \textbf{56.4}\sd{1.2} \\ %
\textit{Best of all heads} & 89.2\sd{0.6} & 88.5\sd{4.0} & 84.6\sd{1.1} & 75.7\sd{1.0} & 57.0\sd{1.3} & 55.6\sd{0.3} \\ %
\textit{Best video encoder} & 31.9\sd{1.9} & 46.1\sd{0.6} & 76.0\sd{2.3} & 66.4\sd{1.5} & 34.6\sd{0.4} & 34.2\sd{1.4} \\ %
\bottomrule
\end{tabular}
}
\end{table}

\def\failNPolar{2}
\def\failUsedA{1}
\def\failReasonA{night B, 80 frames}
\def\failAspectA{1.7150}
\def\failUsedB{1}
\def\failReasonB{Zoo Rostock, 47 frames}
\def\failAspectB{2.0000}
\def\failUsedC{1}
\def\failReasonC{643 frames, seen in the gallery one day earlier}
\def\failAspectC{1.0000}

\begin{figure*}[t]
  \centering
  \begin{tikzpicture}[font=\scriptsize, inner sep=0pt]
    \pgfmathsetlengthmacro{\gd}{0.22cm}                       %
    \pgfmathsetlengthmacro{\gr}{0.02cm}                       %
    \pgfmathsetlengthmacro{\fh}{(\textwidth - 2*\gd) / (3*(\failAspectA + \failAspectB + \failAspectC))}
    \pgfmathsetlengthmacro{\xA}{0pt}
    \pgfmathsetlengthmacro{\xB}{3*\failAspectA*\fh + \gd}
    \pgfmathsetlengthmacro{\xC}{3*(\failAspectA + \failAspectB)*\fh + 2*\gd}
    \foreach \s/\l/\name in {A/a/\bat{}, B/b/\polar{}, C/c/\grizzly{}} {
      \pgfmathsetlengthmacro{\x}{\csname x\s\endcsname}
      \pgfmathsetlengthmacro{\fw}{3*\csname failAspect\s\endcsname*\fh}
      \node[anchor=south west, font=\footnotesize] at (\x, 0.05cm) {(\l)~\name};
      \foreach \m/\r in {rgb/0, sil/1, pose/2} {
        \pgfmathsetlengthmacro{\y}{-\r*(\fh + \gr)}
        \node[anchor=north west] at (\x, \y) {\csname zimgC@\s_\m\endcsname};
      }
    }
  \end{tikzpicture}
  \caption{Hard test tracklets, one per dataset, that almost no model identifies, each with a likely reason. \bat{}: the bat appears in few training tracklets. \polar{}: an unusual camera perspective. \grizzly{}: a dark scene with the bear far from the camera.}
  \label{fig:failures}
\end{figure*}
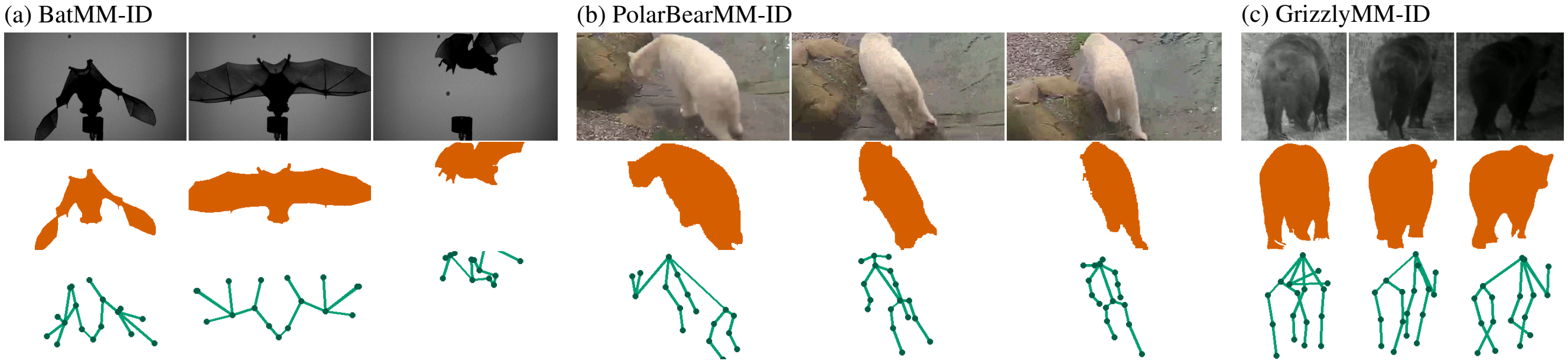

\begin{figure*}[t]
  \centering
  \includegraphics[width=\textwidth]{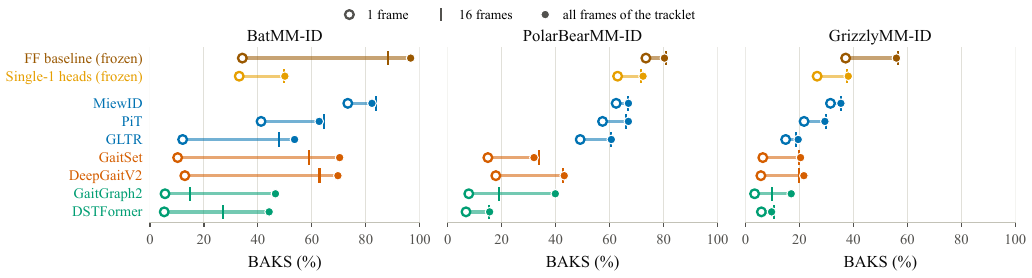}
  \caption{Every model scores higher on all frames of a tracklet than on one. Test BAKS on one (hollow), 16 (tick) and all test frames (filled), without retraining. Every value is a mean over three seeds. Orange: frozen heads. Brown: the FF baseline. Light orange: Single-1 as the mean of the ten encoders.}
  \label{fig:frames}
\end{figure*}

\subsection{Re-identification without RGB}
\label{sec:results-task}

\paragraph{Can silhouettes and poses identify animals?}
\Cref{tab:main} compares the seven task models. We observe that every silhouette and pose model scores above chance on every dataset.
On \bat{}, the silhouette model GaitSet reaches 70.3 BAKS (chance 3.5). On the bears, the best silhouette model reaches 43.1 on \polar{} and 21.7 on \grizzly{} (chance 4.8 and 2.8).
On \polar{}, both silhouette models also stay above chance when ranked within the zoo, so recognising the zoo does not explain this result (\AppQone{}).

\paragraph{How large is the gap to RGB?}
On every dataset, the best RGB model is ahead of the best silhouette model, which is ahead of the best pose model (\cref{fig:frames}).
The gap is smallest in the lab: on \bat{}, GaitSet reaches 70.3 against 83.5 for the best RGB model. On the bears, the best silhouette model reaches about two thirds of the best RGB score.
Two things limit this comparison. Only the RGB models are pretrained, so part of the gap may come from pretraining and not from the input. Silhouettes and poses are also predicted by models, and their errors can lower the scores of these two modalities.
Wild brown bears are hard for every model: no task model exceeds 34.9 BAKS, and a few queries are missed by almost all models (\cref{fig:failures}).

Overall, animals can be re-identified from silhouettes and 2D poses alone, but with lower accuracy than from RGB.

\subsection{Frozen image encoders}
\label{sec:results-fm}

\paragraph{Can frozen image encoders replace task-specific training?}
We compare the task models with small heads trained on frozen image encoders (\cref{tab:main}, bottom).
The FF baseline outperforms the best task model on all three datasets: 88.1 against 83.5 BAKS on \bat{}, 80.8 against 67.0 on \polar{} and 56.6 against 34.9 on \grizzly{}.
However, training a head on top of the features is important. The best zero-shot encoder falls below the best task model on every dataset.

The best encoder differs between datasets.
On both bear datasets, a general-purpose DINOv3 encoder performs best. On \bat{}, the animal re-ID model MiewID achieves the best results.
The DINOv3 encoders perform substantially worse on bats (\AppQone{}). One possible reason is that small, dark bats differ from the images used during pretraining.
We also evaluate frozen video encoders with the same heads and input frames. None outperforms the best image encoder on any of our datasets.

Overall, a pretrained image encoder with a small trained head outperforms the seven task models on our three datasets without end-to-end training. We therefore adopt FF as our benchmark baseline. Animal-specific models may close this gap.

\subsection{Which aspects of video improve performance}
\label{sec:results-video}

\begin{figure}[t]
  \centering
  \input{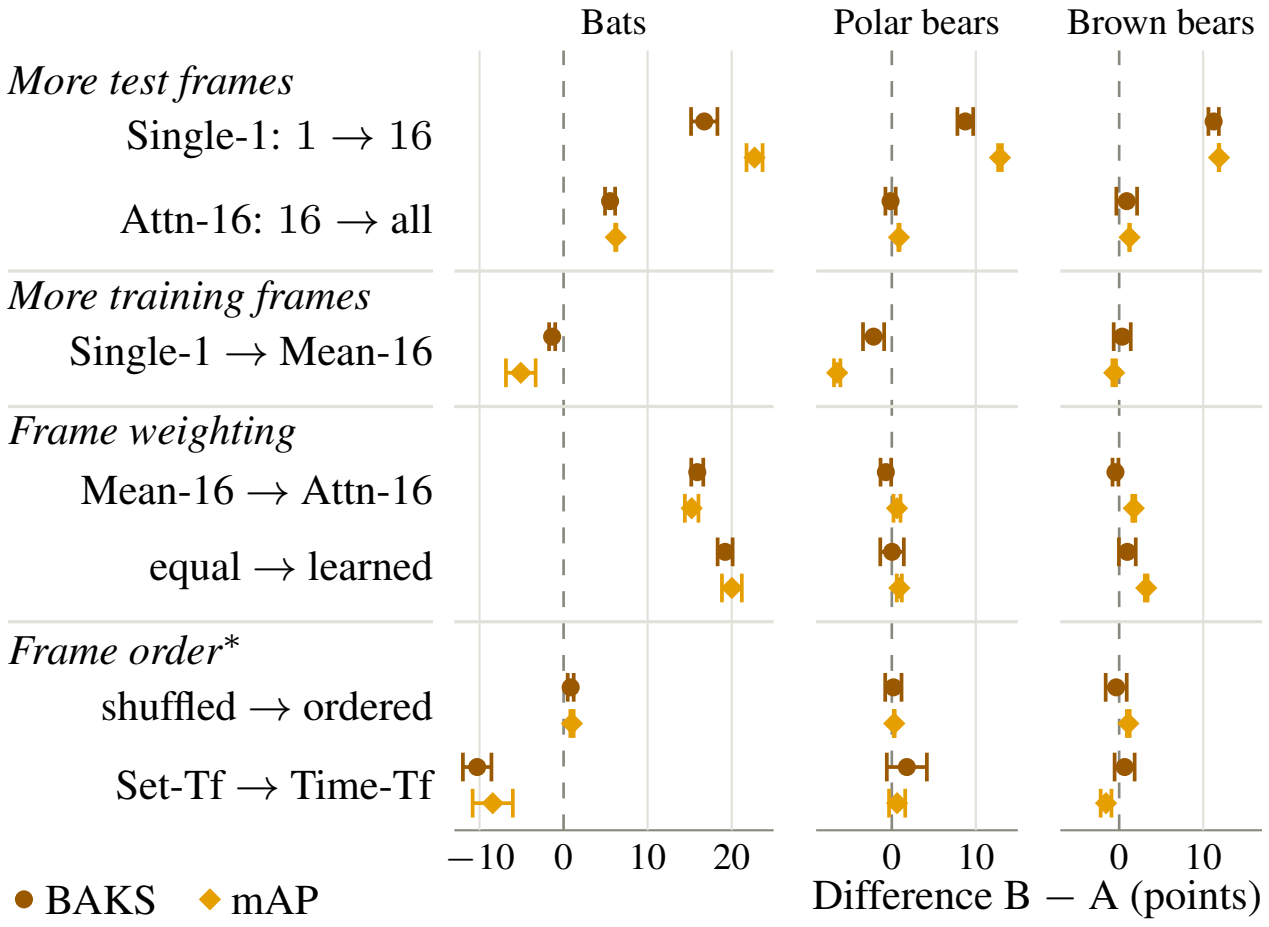}
  \caption{The four factors of the second question as differences B $-$ A between frozen heads (\cref{sec:experiments}), on 16 test frames unless stated (all: every frame of the tracklet). Mean-16 $\to$ Attn-16: on all frames. Equal $\to$ learned: Attn-16 with its attention weights forced equal against its learned weights. Bars: $\pm$ one standard deviation over the three seeds. Some bars are too narrow to be visible behind their marker. $^{\ast}$Four encoders.}
  \label{fig:factors}
\end{figure}

\paragraph{Do more frames help?}
More test frames help. With 16 test frames instead of one, the Single-1 heads gain 8.7 to 16.7 BAKS (\cref{fig:factors}), and this needs no retraining. The task models gain as well (\cref{fig:frames}).
However, the number of frames needed differs between datasets: on \bat{}, using all frames instead of 16 adds another 5.5 BAKS for Attn-16, whereas on \polar{} it adds nothing.

In contrast, more training frames do not help. Mean-16 is trained on 16 frames and Single-1 on one, yet on 16 test frames Mean-16 gains at most 0.4 BAKS over Single-1 and even loses 6.5 mAP points on \polar{}.
A possible reason is where the identity loss is applied. Single-1 is trained on single frames, so each frame must identify the animal on its own, whereas Mean-16 is trained only on the average of 16 frames. Accordingly, Mean-16 scores lower than Single-1 on one test frame (\AppQtwo{}).

\paragraph{Does it matter how the frames are weighted?}
Learned frame weighting helps most on \bat{}. There, Attn-16 outperforms Mean-16 by 15.9 BAKS on all test frames.
Forcing the same Attn-16 heads to use equal weights lowers BAKS by 19.2 points on 16 test frames.
On the bears, the gains are smaller and limited to mAP, where they reach at most 3.2 points.
The learned weights also show which frames the heads prefer: bats with open wings, and bears whose face or whole side is visible (\AppQtwo{}).

\paragraph{Does frame order help?}
\label{sec:results-order}
Shuffling the test frames of Time-Tf changes BAKS and mAP by about one point at most.
Adding timestamps (Set-Tf$\to$Time-Tf) brings no benefit either. On \bat{}, BAKS even drops by 10.3 points, while the scores on the bears stay largely unchanged.

\section{Conclusion}
\label{sec:conclusion}

Animal re-ID has relied mostly on single RGB images, and each released video re-ID dataset covers a single species.
\benchmarkname{} brings three species from the lab, the zoo and the wild into one benchmark. Every tracklet has RGB, silhouettes and 2D poses, and the splits separate independent encounters.
This allowed us to answer two questions across species and recording settings.
First, animal identity is not limited to RGB appearance. Silhouettes and 2D poses allow re-ID above chance on every dataset, most clearly in the lab. RGB remains the strongest modality.
Second, video helps mainly because it provides more frames at test time, which needs no retraining. Training on more frames gives no consistent gain.
Furthermore, an attention head that weights the frames can improve the performance.
We obtained these video results with small heads on frozen image encoders. This simple design also outperforms the task models on every dataset. We propose it as the FF baseline, the starting point for future methods on the benchmark.

\paragraph{Implications for monitoring.}
First, re-ID systems should use many frames of a tracklet and not one, because some frames show more identity information than others. An attention head can learn which frames are important.
Second, if RGB recordings cannot be shared, silhouettes and 2D poses may be an alternative. They keep useful identity information at lower accuracy.

\paragraph{Limitations and open questions.}
Our silhouettes and poses are predicted, and the re-ID models that use them are trained from scratch. Better silhouette and pose models and multimodal fusion may therefore narrow the gap to RGB.
The benchmark also makes a biological question testable: does motion alone identify an individual? Silhouettes and poses separate movement from RGB appearance, and the small effect of frame order in our experiments does not settle this question.
Finally, re-ID in the wild remains the main challenge. Two of our datasets come from controlled environments, and \grizzly{} is difficult for every model we evaluated.

We release the data, protocols and baselines so that these questions can be studied across modalities and species.

\section*{Acknowledgements}
We sincerely thank all zoos that contributed data to this project: Tiergarten Nürnberg, Tiergarten Schönbrunn, Tierpark Berlin-Friedrichsfelde, Tierpark Neumünster, Zoo Hannover, Zoo Karlsruhe and Zoo Rostock.
We also thank the CV4Ecology Workshop, where part of this work was developed.

\section*{LLM Usage Statement}
We used large language models from OpenAI (GPT) and Anthropic (Claude).
They drafted and edited text and helped to search and check related work.
They also wrote code for experiments, analysis and figures, partly as agents that carried out multi-step tasks.
No LLM was used to label or process the data.
The authors reviewed, edited and approved all tool-generated content.

{\small
\bibliographystyle{ieeenat_fullname}
\bibliography{egbib}
}

\clearpage
\appendix

\def\attnEntropyA{0.59}
\def\attnMaxA{0.61}
\def\attnEntropyB{0.85}
\def\attnMaxB{0.18}
\def\attnEntropyC{0.95}
\def\attnMaxC{0.11}
\def\attnEntropyD{0.68}
\def\attnMaxD{0.40}
\def\attnEntropyE{0.89}
\def\attnMaxE{0.16}
\def\attnEntropyF{0.97}
\def\attnMaxF{0.10}
\def\attnEntropyG{0.71}
\def\attnMaxG{0.46}
\def\attnEntropyH{0.91}
\def\attnMaxH{0.17}
\def\attnEntropyI{0.96}
\def\attnMaxI{0.12}
\def\attnMeanEntropyBatVID{0.88}
\def\attnCandidatesBatVID{122}
\def\attnQueriesBatVID{879}
\def\attnMeanEntropyPolar{0.93}
\def\attnCandidatesPolar{11}
\def\attnQueriesPolar{360}
\def\attnMeanEntropyGrizzlyVID{0.91}
\def\attnCandidatesGrizzlyVID{31}
\def\attnQueriesGrizzlyVID{446}

The appendix has three sections that follow the main paper: benchmark details (\cref{sec:app-benchmark}), models and training (\cref{sec:app-models}) and further results (\cref{sec:app-results}).

\section{Benchmark details}
\label{sec:app-benchmark}

\subsection{Datasets and annotation}
\label{sec:app-data}
\label{sec:suppl-data}
\label{sec:suppl-pose}

\paragraph{Ethics and permits.}
All recordings were made with the approval of the hosting institutions and the responsible authorities. All recordings were observational and non-invasive.

\paragraph{Tracklets and frames.}
The frame rate is 60 fps on \bat{}, 30 fps on \grizzly{} and 12.5 fps on \polar{}.
On \bat{}, the fixed top-down camera at the nectar feeder records one bat at a time. We therefore use the frames uncropped ($720{\times}420$).
On \polar{}, YOLOv5~\cite{jocher2020yolov5} detects the bear. Its box is widened to an aspect ratio of 2:1, and the crop is resized to $256{\times}128$.
On \grizzly{}, MegaDetector v5~\cite{beery2019efficient} detects the bear, and a greedy IoU tracker links the boxes into tracklets. We checked the tracklets by hand. Each box is widened to a square around its centre, and the crop is resized to $512{\times}512$. At the image border, the square is shifted instead of padded.
Each \grizzly{} tracklet is cut to the frames in which at least half of the bear is visible. Frames that show only a nose or a tail are therefore excluded.
The camera-trap footage of \grizzly{} contains no people.

\begin{table}[t]
  \centering
  \caption{Pose models: keypoint mAP (\%) on the training and held-out folds of a four-fold cross-validation. Values are means over the folds. The folds split identities on \bat{} and \polar{}. \grizzly{} shows camera 1, and the camera-2 model is trained the same way. T: pretrained backbone with a new decoder. F: pretrained backbone and decoder. M: F with memory replay. The pretrained model is the bird model on \bat{} and SuperAnimal-Quadruped on the bears. TD: ImageNet weights without transfer. Bold: the selected model.}
  \label{tab:pose}
  \footnotesize
  \setlength{\tabcolsep}{4pt}
  \begin{tabular}{@{}lrr@{}}
\toprule
Model & Train & Held out \\
\midrule
\multicolumn{3}{@{}l}{\textit{\bat{}}} \\
\textbf{HRNet-W32 TD} & 99.7 & \textbf{90.8} \\ %
ResNet-50 T & 99.4 & 90.4 \\ %
ResNet-50 TD & 99.1 & 90.0 \\ %
ResNet-50 F & 91.6 & 84.6 \\ %
ResNet-50 M & 87.7 & 82.1 \\ %
\midrule
\multicolumn{3}{@{}l}{\textit{\polar{}}} \\
\textbf{HRNet-W32 T} & 99.2 & \textbf{82.8} \\ %
HRNet-W32 F & 95.0 & 81.6 \\ %
HRNet-W32 M & 94.0 & 80.2 \\ %
RTMPose TD & 100.0 & 75.5 \\ %
CSPNeXt TD & 99.9 & 74.2 \\ %
ResNet-50 TD & 99.8 & 72.5 \\ %
HRNet-W32 TD & 99.9 & 71.7 \\ %
DLCRNet (bottom-up) & 97.4 & 57.8 \\ %
\midrule
\multicolumn{3}{@{}l}{\textit{\grizzly{}, camera 1}} \\
\textbf{HRNet-W32 T} & 97.0 & \textbf{81.0} \\ %
HRNet-W32 F & 90.5 & 80.0 \\ %
HRNet-W32 M & 81.6 & 74.5 \\ %
HRNet-W32 TD & 98.3 & 72.6 \\ %
ResNet-50 TD & 98.8 & 71.8 \\ %
\bottomrule
\end{tabular}

\end{table}

\begin{table*}[t]
  \centering
  \caption{Split composition. Each cell gives tracklets / identities / frames, and the validation column gives tracklets / identities. The training split is the gallery, and the validation tracklets are not part of it. Distr.: identities with gallery tracklets but no query. Chance: BAKS / mAP / Rank-1 (R1) on the test split. The 3,033 \bat{} tracklets of the 27 bats seen only in night B are not listed. They are reserved for open-set evaluation.}
  \label{tab:splits}
  \footnotesize
  \setlength{\tabcolsep}{4pt}
  \begin{tabular}{@{}lrrrrc@{}}
\toprule
Dataset & Train & Validation & Test & Distr. & Chance BAKS / mAP / R1 \\
\midrule
\bat{} & 2,461 / 31 / 196,217 & 345 / 22 & 879 / 23 / 70,117 & 8 & 3.5 / 5.3 / 5.0 \\ %
\polar{} & 813 / 21 / 60,456 & 143 / 21 & 360 / 21 / 26,926 & 0 & 4.8 / 5.5 / 4.8 \\ %
\grizzly{} & 1,136 / 43 / 380,220 & 202 / 30 & 446 / 36 / 146,014 & 7 & 2.8 / 7.9 / 7.4 \\ %
\bottomrule
\end{tabular}

\end{table*}

\paragraph{Pose models.}
The keypoints were annotated in the napari GUI~\cite{napari2019}.
We compared top-down heatmap models of DeepLabCut. Their animal detector is a Faster R-CNN with a MobileNetV3-Large FPN backbone.
Each model starts either from ImageNet weights or from a pretrained model of the DeepLabCut model zoo. The pretrained model is the bird model on \bat{} and SuperAnimal-Quadruped~\cite{ye2024superanimal} on the bears. We tested three kinds of transfer: a pretrained backbone with a new decoder (T), a pretrained backbone and decoder (F), and both with the memory-replay fine-tuning of~\cite{ye2024superanimal} (M).
On \polar{}, we also compared RTMPose, CSPNeXt and the bottom-up DLCRNet (\cref{tab:pose}).
All models are trained with AdamW and the same augmentation. It applies a random affine transform with rotations of up to $\pm 30^{\circ}$ with probability one half, and adds Gaussian noise and motion blur.
We compare the models by the keypoint mAP~\cite{lin2014microsoft} on the held-out fold of a four-fold cross-validation. The folds split identities on \bat{} and \polar{}. On \grizzly{}, we train one model per camera. We ran the comparison on camera 1 only and trained the camera-2 model with the selected settings.
The best model is an HRNet-W32 from ImageNet weights on \bat{} and the SuperAnimal-Quadruped HRNet-W32 with a new decoder on both bear datasets. We then retrain it on all annotated frames, including frames of the test recordings, and use it to predict the keypoints of every frame. The final model has therefore seen more annotated frames than the models in \cref{tab:pose}.
On the bears, transfer from the quadruped model scores higher on the held-out fold than ImageNet initialisation. On \bat{}, transfer from the bird model brings no clear gain, and two of the three variants score lower (\cref{tab:pose}). A possible reason is that birds differ too much from bats.

\paragraph{Silhouettes.}
SAM~2 (Hiera-L)~\cite{ravi2025sam} segments every frame on its own, prompted with all predicted keypoints of the frame. We apply no confidence threshold, because low-confidence keypoints can mark the periphery of the body, such as wing tips. Dropping them would truncate the silhouette. We keep the candidate mask with the highest predicted quality.
We do not propagate masks through the video, because propagation was unreliable under fast motion and occlusion in our tests.
On \bat{}, a fixed region masks out the feeding apparatus.
We cannot measure silhouette quality without ground-truth masks. Since the prompts are the predicted keypoints, a wrong pose can also corrupt the silhouette.

\subsection{Splits and chance levels}
\label{sec:app-splits}
\label{sec:suppl-splits}

\Cref{tab:splits} gives the composition of each split.
On \polar{}, we only consider groups of test cameras that leave every bear at least two tracklets in each split.

\paragraph{Chance levels.}
For a query whose identity has $P$ of the $N$ gallery tracklets, a random ranking has Rank-1 $P/N$ and $\mathbb{E}[\mathrm{AP}]=\big[H_N+(P-1)(N-H_N)/(N-1)\big]/N$, with $H_N$ the $N$-th harmonic number. Chance Rank-1 and mAP average these values over the queries. Chance BAKS first averages $P/N$ per identity and then over the identities.

\section{Models and training}
\label{sec:app-models}
\label{sec:suppl-models}
\label{sec:suppl-recipes}
\label{sec:suppl-ladder}

\paragraph{Task models.}
\Cref{tab:recipes} gives the training recipe and the size of every task model, and \cref{tab:deviations} lists the deviations from the settings of the original papers with their reason or effect.
Two models stopped early. GaitSet stopped early on every dataset and with every seed. MiewID stopped early on both bear datasets with every seed and on \bat{} with two of the three seeds. All other models trained for their full schedule.

\paragraph{Heads.}
\Cref{tab:heads-recipe} defines the heads and gives their shared training settings.
Unless stated otherwise, the heads are tested on 16 frames per tracklet.
The heads are trained on stored features. Therefore, no image augmentation is applied to them, whereas the task models are trained with their own augmentations.

\paragraph{Encoder features.}
We store one feature of dimension $d$ per frame. For the supervised ViT-L and the DINO models, it is the class token concatenated with the mean patch token. For I-JEPA, it is the mean patch token. For SigLIP~2, it is the pooled embedding concatenated with the mean patch token. For ResNet-50, BioCLIP~2, MegaDescriptor and MiewID, it is the model's pooled or projected embedding. Each encoder uses its own preprocessing. This gives $d = 2048$ for ResNet-50, ViT-L, DINOv2-L, DINOv3-L and SigLIP~2-L, 2560 for DINOv3-H+, 1280 for I-JEPA-H, 768 for BioCLIP~2, 1536 for MegaDescriptor-L and 2152 for MiewID. The video encoders store the mean patch token of each temporal position, with $d = 1024$ for V-JEPA~2-L and VideoMAE-L and 1408 for V-JEPA~2-g and InternVideo2-1B.
We also checked whether the pretraining data of the encoders overlap with \polar{}. MegaDescriptor is trained on 29 of the 31 datasets of~\cite{cermak2024wildlifedatasets}, which do not include \polaroriginal{}. MiewID's model card lists no polar bear among its species. The general-purpose encoders are trained on ImageNet or on larger web image collections. For them, an overlap with the 13 public bears of~\cite{zuerl2023polarbearvidid} cannot be ruled out.

\paragraph{Learning-rate search.}
The learning rate and weight decay of each head are chosen on validation (\cref{tab:heads-recipe}). To test how much this search matters, we also train every Single-1, Mean-16 and Attn-16 head at the default learning rate $10^{-3}$ and weight decay $10^{-4}$. The mean over the ten encoders then changes by at most 1.9 BAKS per head and dataset.

\begin{table*}[t]
  \centering
  \caption{Training recipes and sizes of the task models. Batch: in tracklets. $P{\times}K$ means $P$ identities with $K$ tracklets each. Frames: frames per tracklet in training / at test. Here, rand.\ is random, consec.\ consecutive, even evenly spaced, chunks one frame per equal chunk, centre the central window and all every frame. Patience: validations without improvement before training stops. Validation runs every 5 epochs, and the count starts after the last learning-rate change. --: the full schedule runs. Params: trainable parameters on \polar{}. They differ by ${<}0.3$\,M on the other datasets. MiewID uses sub-centre ArcFace with 3 sub-centres~\cite{deng2020subcenter}. $^{\ddagger}$Never reached, because the rate changes every epoch (DSTFormer) or last at epoch 480 (GLTR). $^{\P}$Counted from epoch 44, when the rate reaches its floor (\cref{tab:deviations}). $^{\S}$The first frame of each of $T$ equal chunks. Missing frames are filled with the last frame. Pose tracklets shorter than 60 frames are mirror-padded in training and at test.}
  \label{tab:recipes}
  \footnotesize
  \setlength{\tabcolsep}{3pt}
  \begin{tabular}{@{}lllrp{0.30\textwidth}rrr@{}}
    \toprule
    Model & Batch & Frames & Input & Optimiser, schedule & Epochs & Patience & Params \\
    \midrule
    MiewID     & 16, shuffled  & 1 rand. / 8 even$^{\S}$         & $440{\times}440$ & Adam~\cite{kingma2015adam} $8.97\cdot10^{-4}$, 15-epoch warm-up, then $\times0.8$ per epoch to $1.4\cdot10^{-6}$ & 200 & 10$^{\P}$ & 51.2\,M \\
    PiT        & $2{\times}4$  & 8 chunks / 8 even$^{\S}$        & $256{\times}128$ & SGD $10^{-2}$, 5-epoch warm-up, cosine to $2\cdot10^{-5}$; float16 & 120 & -- & 115.1\,M \\
    GLTR       & 10, shuffled  & 16 consec. / all         & $256{\times}128$ & SGD $10^{-2}$, step (120 epochs, $\times0.1$) & 501 & 10$^{\ddagger}$ & 24.5\,M \\
    \midrule
    GaitSet    & $8{\times}8$  & 30 rand. / all           & $64{\times}44$   & Adam $10^{-4}$, constant & 2000 (cap) & 10 & 2.6\,M \\
    DeepGaitV2 & $8{\times}8$  & 30 even$^{\S}$ / all            & $64{\times}44$   & SGD $0.1$, multi-step at 200, 400, 500 ($\times0.1$) & 600 & -- & 8.1\,M \\
    \midrule
    GaitGraph2 & 128, shuffled & 60 consec. / 60 centre   & 17 joints        & AdamW~\cite{loshchilov2019decoupled} $5\cdot10^{-3}$, one-cycle & 200 & -- & 0.35\,M \\
    DSTFormer  & $8{\times}4$  & 60 consec. / 60 even$^{\S}$ & 17 joints        & AdamW $10^{-4}$ (heads $\times10$), step (1 epoch, $\times0.99$) & 300 & 10$^{\ddagger}$ & 60.3\,M \\
    \bottomrule
  \end{tabular}
\end{table*}

\begin{table*}[t]
  \centering
  \caption{Deviations from the training settings of the original papers, with the reason or effect. Ref.: the reference implementation or paper.}
  \label{tab:deviations}
  \footnotesize
  \setlength{\tabcolsep}{4pt}
  \begin{tabular}{@{}lp{0.42\textwidth}p{0.42\textwidth}@{}}
    \toprule
    Model & Deviation & Reason \\
    \midrule
    all but PiT & bfloat16 autocast in training and evaluation (ref.: float32; float16 for DeepGaitV2) & training speed. Features are ranked in float32. \\
    all & one epoch is one pass over the training tracklets & one definition for all models. PiT's ref.\ epoch is a pass over the identities, so its 120 epochs are ${\sim}10\times$ the ref.\ iterations on \polar{}. OpenGait~\cite{fan2023opengait} counts iterations. \\
    \midrule
    MiewID & settings of the public code for $440{\times}440$ inputs, with horizontal flip and gradient clipping added & the paper describes a $256{\times}256$ variant, and the training configuration of the released weights is not published \\
    MiewID & early stopping with a patience of 10 validations, counted from epoch 44, when the learning rate reaches its floor & no number of epochs is published \\
    PiT & camera embedding used as in the ref.\ code, which numbers the cameras separately in training and test & kept as in the ref.; no embedding is fitted to a held-out camera \\
    GLTR & frame-level ResNet-50 pretraining stage skipped; trunk from ImageNet & simplification of the two-stage recipe \\
    \midrule
    GaitSet & $8{\times}8$ tracklets per batch (ref.\ $8{\times}16$) & small datasets. Identities with few tracklets repeat them with new frames. \\
    GaitSet & train to saturation with early stopping, cap 2000 epochs (ref.\ 80k iterations, ${\sim}13{,}000$ epochs on \polar{}) & training time \\
    DeepGaitV2 & $8{\times}8$ tracklets per batch (ref.\ $8{\times}16$) & GPU memory and dataset size \\
    DeepGaitV2 & 30 evenly spaced frames (ref.\ 30 ordered frames with skip 4); test silhouettes resized, not height-aligned and cut & closest sampler and transform in our code \\
    DeepGaitV2 & 600 epochs, milestones at the ref.\ fractions (ref.\ 60k iterations at batch 128 on CASIA-B, about 940 epochs) & one training budget per model \\
    \midrule
    GaitGraph2 & batch 128 (ref.\ 768) & 768 exceeds some training sets \\
    DSTFormer & re-ID head added, trained with a supervised contrastive and a cross-entropy loss on the normalised embedding; human-pretrained weights not loaded & MotionBERT has no re-ID objective; the joint semantics differ \\
    DSTFormer & 60 frames per clip (ref.\ 243) & the animal tracklets are shorter \\
    \bottomrule
  \end{tabular}
\end{table*}

\begin{table*}[t]
  \centering
  \caption{Heads on frozen features (\cref{sec:foundation}) and the training settings shared by all trained heads. $\tau$: position of the frame in the tracklet, normalised to $[0,1]$. It is not a time in seconds. LR: learning rate; WD: weight decay.}
  \label{tab:heads-recipe}
  \footnotesize
  \setlength{\tabcolsep}{4pt}
  \begin{tabular}{@{}lp{0.80\textwidth}@{}}
    \toprule
    \multicolumn{2}{@{}l}{\textit{Heads}} \\
    Zero-shot & L2-normalised mean of the L2-normalised frame features; not trained \\
    Single-1, Mean-16 & LayerNorm and a linear projection to width 512 per frame, mean over the frames, BatchNorm; trained on one (Single-1) or 16 frames (Mean-16), scored on $T$ frames \\
    Attn-16 & Mean-16 with attention pooling (one learned query, 8 heads, LayerNorm) instead of the mean; equal weights: a trained Attn-16 with its attention weights forced equal at test \\
    Set-Tf & a two-layer pre-norm transformer encoder (8 heads, FFN width 1024, dropout 0.1) over the frames without positions, then attention pooling; exactly permutation-invariant \\
    Time-Tf & Set-Tf plus a fixed sinusoidal encoding of $\tau$ added to the frame tokens. The encoding has no parameters, so Set-Tf and Time-Tf have identical initial weights per seed. $\tau = t/(L-1)$ for frame $t = 0, \dots, L-1$ of a tracklet of $L$ frames \\
    Frames & one frame per equal segment (training: random within it; test: its centre) \\
    \midrule
    \multicolumn{2}{@{}l}{\textit{Shuffled test frames} (Set-Tf and Time-Tf on DINOv3-L, DINOv3-H+, MiewID, DINOv2-L)} \\
    Shuffled & a trained Time-Tf with its frame features permuted at test, so that no frame keeps its timestamp. The timestamps stay in order. Mean over five permutations \\
    \midrule
    \multicolumn{2}{@{}l}{\textit{Training settings}} \\
    Loss & cross-entropy on an ArcFace classifier~\cite{deng2019arcface} (scale 30, margin 0.3\,rad) \\
    Optimiser & AdamW~\cite{loshchilov2019decoupled}, no WD on biases and norms; 2-epoch linear warm-up from $0.1\times$, cosine to $10^{-6}$~\cite{loshchilov2017sgdr}, 100 epochs; batch of 64 tracklets, shuffled; float32 \\
    Grid & LR $\{3\cdot10^{-5}, 10^{-4}, 3\cdot10^{-4}, 10^{-3}\}$ $\times$ WD $\{10^{-4}, 5\cdot10^{-2}\}$, seed 0; Set-Tf also LR $10^{-5}$. Time-Tf uses Set-Tf's selected point and seeds \\
    Selection & best validation $(\mathrm{mAP}+\text{Rank-1})/2$, checked every 5 epochs; the other two seeds at the selected point; test scored once \\
    \bottomrule
  \end{tabular}
\end{table*}

\clearpage %
\makeatletter\global\@colht\textheight \global\@colroom\@colht \global\vsize\@colroom\makeatother %
\section{Further results}
\label{sec:app-results}

\subsection{Question 1 and the FF baseline}
\label{sec:app-q1}
\label{sec:suppl-results}

\Cref{tab:full} gives the Rank-1 of the task models. Their BAKS and mAP are in \cref{tab:main}.

\begin{table}[!ht]
  \centering
  \caption{Rank-1 (\%) of the task models on the test split, as the mean over three seeds. Bold: best per column. On \bat{}, two bats account for 366 and 168 of the 879 queries, so they dominate this metric.}
  \label{tab:full}
  \footnotesize
  \setlength{\tabcolsep}{4pt}
  \begin{tabular}{@{}lrrr@{}}
\toprule
Model & \bat{} & \polar{} & \grizzly{} \\
\midrule
\textit{Chance} & \textit{5.0} & \textit{4.8} & \textit{7.4} \\ %
\midrule
MiewID & 84.0 & 64.1 & \textbf{45.5} \\ %
PiT & 73.0 & \textbf{67.7} & 37.1 \\ %
GLTR & 76.3 & 62.4 & 22.8 \\ %
\midrule
GaitSet & \textbf{84.9} & 31.7 & 31.7 \\ %
DeepGaitV2 & 81.8 & 38.9 & 36.3 \\ %
\midrule
GaitGraph2 & 51.3 & 35.6 & 21.0 \\ %
DSTFormer & 28.1 & 15.5 & 16.3 \\ %
\bottomrule
\end{tabular}

\end{table}

\paragraph{Frozen-encoder rows of the main table.}
The frozen-encoder rows of \cref{tab:main} are defined as follows. All of them are tested on 16 frames, except InternVideo2-1B in the video row, which takes 8.
The best zero-shot encoder is MiewID on \bat{} and DINOv2-L on both bear datasets.
The row ``Mean-16, mean of 10 enc.'' is the mean over the ten image encoders.
\Cref{tab:best} lists the encoder and head of the FF baseline and of the best of all heads per dataset.
The best of all heads is the combination of encoder and head with the highest BAKS on the test queries. It is taken from the ten image encoders with Single-1, Mean-16 and Attn-16 and from the four encoders with Set-Tf and Time-Tf. It is therefore a reference and not a selected model.
The row of the best video encoder is explained in \cref{sec:suppl-video}.

\Cref{tab:ladder-full} gives the BAKS of every image encoder with Zero-shot, Single-1, Mean-16 and Attn-16.
Zero-shot is given on 16 test frames and on all frames of the tracklet. For Zero-shot, we L2-normalise the feature of every frame, average the features over the tracklet and normalise again.

\begin{table}[!ht]
  \centering
  \caption{The best combination per dataset. FF baseline: encoder and head chosen on validation. Best of all heads: the combination with the highest test BAKS among the heads of \cref{tab:ladder-full} and \cref{tab:order-heads}. BAKS (\%), mean \sd{sd} over three seeds.}
  \label{tab:best}
  \footnotesize
  \setlength{\tabcolsep}{3pt}
  \resizebox{\columnwidth}{!}{\begin{tabular}{@{}llrlr@{}}
\toprule
 & \multicolumn{2}{c}{FF baseline} & \multicolumn{2}{c}{Best of all heads} \\
\cmidrule(lr){2-3} \cmidrule(l){4-5}
 & Encoder, head & BAKS & Encoder, head & BAKS \\
\midrule
\bat{} & MiewID, Attn-16 & 88.1\sd{2.2} & MiewID, Set-Tf & 89.2\sd{0.6} \\ %
\polar{} & DINOv3-H+, Mean-16 & 80.8\sd{0.5} & DINOv3-L, Attn-16 & 84.6\sd{1.1} \\ %
\grizzly{} & DINOv3-H+, Attn-16 & 56.6\sd{1.5} & DINOv3-H+, Mean-16 & 57.0\sd{1.3} \\ %
\bottomrule
\end{tabular}
}
\end{table}

\begin{table*}[t]
  \centering
  \caption{Zero-shot and the three trained heads per image encoder: BAKS (\%) on 16 test frames. Single-1: on one frame. Zero-shot all: on every frame of the tracklet. Trained heads: mean over three seeds. Mean (10 enc.): mean $\pm$ sd over the ten encoders. Bold: best encoder per column. Encoders as in \cref{tab:encoders}. IN: ImageNet.}
  \label{tab:ladder-full}
  \footnotesize
  \setlength{\tabcolsep}{3pt}
  \resizebox{\textwidth}{!}{\begin{tabular}{@{}lccccccccccccccc@{}}
\toprule
& \multicolumn{5}{c}{\bat{}} & \multicolumn{5}{c}{\polar{}} & \multicolumn{5}{c}{\grizzly{}} \\
\cmidrule(lr){2-6} \cmidrule(lr){7-11} \cmidrule(l){12-16}
Encoder & Zero-shot & Zero-shot all & Single-1 & Mean-16 & Attn-16 & Zero-shot & Zero-shot all & Single-1 & Mean-16 & Attn-16 & Zero-shot & Zero-shot all & Single-1 & Mean-16 & Attn-16 \\
\midrule
\textit{Chance} & \multicolumn{5}{c}{\textit{3.5}} & \multicolumn{5}{c}{\textit{4.8}} & \multicolumn{5}{c}{\textit{2.8}} \\ %
\midrule
\multicolumn{16}{@{}l}{\textit{Supervised}} \\
ResNet-50 (IN-1k) & 18.6 & 24.9 & 30.9 & 40.9 & 71.1 & 56.3 & 52.6 & 54.4 & 65.5 & 64.2 & 17.3 & 17.0 & 20.2 & 28.2 & 28.5 \\ %
ViT-L (IN-21k) & 19.3 & 22.1 & 32.8 & 53.3 & 75.8 & 55.7 & 54.5 & 59.0 & 72.3 & 69.0 & 18.3 & 19.4 & 28.3 & 39.0 & 40.0 \\ %
\midrule
\multicolumn{16}{@{}l}{\textit{Self-supervised}} \\
DINOv2-L & 16.0 & 13.8 & \textbf{48.8} & 64.6 & 71.0 & \textbf{61.5} & \textbf{61.9} & 73.8 & 81.5 & 84.1 & \textbf{27.1} & \textbf{27.2} & 37.9 & 51.4 & 51.5 \\ %
DINOv3-L & 9.2 & 10.8 & 37.7 & 55.0 & 56.3 & 52.2 & 52.2 & 80.7 & \textbf{83.6} & \textbf{84.6} & 24.7 & 23.9 & 42.1 & 55.6 & 55.7 \\ %
DINOv3-H+ & 10.7 & 9.9 & 37.5 & 50.0 & 54.1 & 48.9 & 48.6 & \textbf{81.4} & 80.8 & 77.5 & 19.7 & 21.5 & \textbf{46.3} & \textbf{57.0} & \textbf{56.6} \\ %
I-JEPA-H & 5.7 & 4.2 & 17.2 & 17.4 & 25.4 & 31.7 & 32.2 & 53.5 & 56.7 & 58.7 & 14.6 & 13.8 & 19.6 & 25.3 & 24.5 \\ %
\midrule
\multicolumn{16}{@{}l}{\textit{Vision--language}} \\
SigLIP 2-L & 5.0 & 5.4 & 22.5 & 32.0 & 48.2 & 44.6 & 46.0 & 58.1 & 61.3 & 62.3 & 17.3 & 16.6 & 23.9 & 36.7 & 36.3 \\ %
BioCLIP 2 & 9.9 & 11.5 & 23.5 & 37.9 & 54.9 & 45.6 & 43.6 & 56.8 & 66.5 & 66.1 & 19.9 & 21.4 & 16.2 & 34.2 & 29.9 \\ %
\midrule
\multicolumn{16}{@{}l}{\textit{Animal re-ID}} \\
MegaDescriptor-L & 28.2 & 40.3 & 33.9 & 59.1 & 71.5 & 40.6 & 40.4 & 50.5 & 58.6 & 57.8 & 16.6 & 17.3 & 13.3 & 23.4 & 21.6 \\ %
MiewID & \textbf{32.1} & \textbf{41.6} & 46.1 & \textbf{74.8} & \textbf{88.1} & 48.9 & 48.1 & 61.7 & 67.6 & 68.1 & 20.3 & 21.4 & 17.8 & 30.8 & 29.4 \\ %
\midrule
Mean (10 enc.) & 15.5\sd{9.2} & 18.4\sd{13.5} & 33.1\sd{10.1} & 48.5\sd{16.8} & 61.6\sd{17.6} & 48.6\sd{8.6} & 48.0\sd{8.2} & 63.0\sd{11.4} & 69.4\sd{9.7} & 69.2\sd{9.7} & 19.6\sd{3.8} & 19.9\sd{3.9} & 26.6\sd{11.6} & 38.2\sd{12.4} & 37.4\sd{13.0} \\ %
\bottomrule
\end{tabular}
}
\end{table*}

\subsubsection{\polar{} within the zoo}
\label{sec:suppl-zoo}
Every polar bear lives in a single zoo, and each zoo holds 2--5 bears. A model that recognised only the zoo and guessed among its bears would reach a BAKS of 33.33. A guess among the $k$ bears of a zoo is correct with probability $1/k$, so each of the seven zoos contributes one expected correct bear out of 21 (\cref{sec:protocol}).
\Cref{tab:zoo} therefore also ranks each query against the gallery tracklets of its own zoo only.
Within the zoo, both silhouette models stay above chance. The frozen heads also keep their BAKS lead over the task models.

\begin{table}[!ht]
  \centering
  \caption{\polar{} ranked over the whole gallery (all) and within the query's own zoo (zoo). Chance is higher within the zoo. Mean \sd{sd} over three seeds. Bold: best task model per column. The frozen heads are tested on 16 frames. Mean rows: mean over the encoders. Italic: the best of all heads by whole-gallery BAKS, chosen on test.}
  \label{tab:zoo}
  \footnotesize
  \setlength{\tabcolsep}{3pt}
  \resizebox{\columnwidth}{!}{\begin{tabular}{@{}lrrrrrr@{}}
\toprule
& \multicolumn{2}{c}{BAKS} & \multicolumn{2}{c}{Rank-1} & \multicolumn{2}{c}{mAP} \\
\cmidrule(lr){2-3} \cmidrule(lr){4-5} \cmidrule(l){6-7}
Model & all & zoo & all & zoo & all & zoo \\
\midrule
\textit{Chance} & \textit{4.76} & \textit{33.33} & \textit{4.76} & \textit{31.79} & \textit{5.49} & \textit{34.22} \\ %
\midrule
MiewID & 65.7\sd{3.8} & \textbf{73.9}\sd{3.2} & 64.1\sd{5.1} & \textbf{76.5}\sd{1.1} & 64.4\sd{3.4} & \textbf{80.9}\sd{0.4} \\ %
PiT & \textbf{67.0}\sd{3.8} & 68.5\sd{4.5} & \textbf{67.7}\sd{2.0} & 70.3\sd{2.2} & \textbf{70.0}\sd{2.3} & 75.4\sd{0.9} \\ %
GLTR & 60.7\sd{2.3} & 67.0\sd{3.7} & 62.4\sd{3.9} & 70.1\sd{5.2} & 62.3\sd{4.6} & 72.7\sd{5.9} \\ %
\midrule
GaitSet & 32.0\sd{2.9} & 65.5\sd{1.4} & 31.7\sd{3.4} & 69.8\sd{1.1} & 35.5\sd{1.3} & 71.3\sd{0.8} \\ %
DeepGaitV2 & 43.1\sd{2.5} & 72.7\sd{2.9} & 38.9\sd{1.3} & 72.8\sd{3.3} & 35.3\sd{0.3} & 67.9\sd{1.0} \\ %
\midrule
GaitGraph2 & 36.8\sd{0.5} & 62.0\sd{2.5} & 35.6\sd{1.2} & 55.9\sd{1.4} & 21.9\sd{2.2} & 47.0\sd{1.8} \\ %
DSTFormer & 17.2\sd{3.1} & 46.3\sd{4.0} & 15.5\sd{2.3} & 43.4\sd{0.3} & 18.3\sd{1.5} & 46.8\sd{1.8} \\ %
\midrule
\multicolumn{7}{@{}l}{\textit{Frozen encoder, trained head ($T{=}16$)}} \\
Mean-16, mean of 10 enc. & 69.4 & 78.1 & 66.0 & 81.0 & 62.5 & 79.3 \\ %
Attn-16, mean of 10 enc. & 69.2 & 78.2 & 65.9 & 81.0 & 62.8 & 79.9 \\ %
Set-Tf, mean of 4 enc. & 76.4 & 85.6 & 72.8 & 88.0 & 71.5 & 87.7 \\ %
FF baseline: DINOv3-H+ Mean-16 & 80.8\sd{0.5} & 90.6\sd{0.7} & 75.4\sd{2.7} & 91.9\sd{1.0} & 71.2\sd{1.0} & 88.8\sd{0.7} \\ %
\textit{Best of all heads: DINOv3-L Attn-16} & \textit{84.6\sd{1.1}} & \textit{89.0\sd{1.4}} & \textit{79.2\sd{1.2}} & \textit{90.6\sd{1.0}} & \textit{75.7\sd{1.0}} & \textit{88.7\sd{1.3}} \\ %
\bottomrule
\end{tabular}
}
\end{table}

\subsubsection{Frozen video encoders}
\label{sec:suppl-video}

An image encoder sees every frame on its own. Motion can then only be used by the head that combines the frame features. A video encoder sees the frames of a clip together and can encode motion in its features. We therefore test whether frozen video encoders give better features for re-ID than frozen image encoders.
For a fair comparison, both kinds of encoder receive the same frames and the same heads.
A frozen video encoder computes its features per clip, so the training frames cannot be drawn anew in every epoch. For each tracklet, we therefore fix a set of clips of 16 frames (8 for InternVideo2). Each clip takes one frame per segment, and together the clips cover every frame of the tracklet. The test clip takes the centre frame of each segment.
We use six image encoders for this comparison: MiewID, MegaDescriptor-L, ViT-L, DINOv2-L, DINOv3-L and DINOv3-H+.
Every video encoder scores below the best image encoder, with both trained heads and on every dataset (\cref{tab:video}).

The row ``Best video encoder'' of \cref{tab:main} gives the video encoder and head with the highest BAKS on the test queries. It is taken from the four video encoders with a mean or an attention head. This is V-JEPA~2-L with a mean head on \bat{}, InternVideo2-1B with an attention head on \polar{} and InternVideo2-1B with a mean head on \grizzly{}.
Its heads are trained on the fixed clips, whereas the other heads of \cref{tab:main} draw new training frames in every epoch. This row is therefore not directly comparable to the others.
The image-encoder heads of \cref{tab:video} are also trained on the fixed clips. They are not part of the best of all heads.

\begin{table*}[t]
  \centering
  \caption{Frozen video encoders against image encoders on the same frames: BAKS (\%), mean \sd{sd} over three seeds. Zero-shot: on the test clip, without a trained head. Mean, attn.: mean and attention heads trained on the same clips. Bold: best per column among the 16-frame and among the 8-frame rows.}
  \label{tab:video}
  \footnotesize
  \setlength{\tabcolsep}{3pt}
  \resizebox{\textwidth}{!}{\begin{tabular}{@{}lrrrrrrrrr@{}}
\toprule
& \multicolumn{3}{c}{\bat{}} & \multicolumn{3}{c}{\polar{}} & \multicolumn{3}{c}{\grizzly{}} \\
\cmidrule(lr){2-4} \cmidrule(lr){5-7} \cmidrule(l){8-10}
Encoder & Zero-shot & mean & attn. & Zero-shot & mean & attn. & Zero-shot & mean & attn. \\
\midrule
\multicolumn{10}{@{}l}{\textit{Video encoders, 16-frame clips}} \\
V-JEPA 2-L & 10.0 & 31.9\sd{1.9} & 24.5\sd{1.2} & 24.0 & 60.5\sd{0.9} & 55.0\sd{0.7} & 8.2 & 18.6\sd{0.5} & 15.4\sd{2.1} \\ %
V-JEPA 2-g & 5.9 & 31.2\sd{2.9} & 26.4\sd{2.3} & 26.9 & 58.4\sd{0.8} & 58.6\sd{2.0} & 12.6 & 21.9\sd{1.3} & 17.5\sd{1.3} \\ %
VideoMAE-L & 8.0 & 21.4\sd{1.2} & 17.7\sd{1.4} & 28.1 & 53.7\sd{1.6} & 55.6\sd{1.8} & 9.0 & 18.6\sd{0.8} & 15.5\sd{0.2} \\ %
\midrule
\multicolumn{10}{@{}l}{\textit{Image encoders, the same 16 frames}} \\
MiewID & \textbf{32.1} & \textbf{74.2}\sd{3.3} & \textbf{86.1}\sd{1.4} & 48.9 & 67.7\sd{0.5} & 65.0\sd{3.8} & 20.3 & 30.0\sd{0.8} & 29.9\sd{1.6} \\ %
MegaDescriptor-L & 28.2 & 60.2\sd{3.3} & 70.2\sd{1.4} & 40.6 & 57.7\sd{3.4} & 60.1\sd{1.5} & 16.6 & 23.7\sd{1.3} & 22.3\sd{1.6} \\ %
ViT-L (IN-21k) & 19.3 & 58.1\sd{3.4} & 74.3\sd{1.2} & 55.7 & 73.6\sd{1.0} & 71.8\sd{1.5} & 18.3 & 36.6\sd{1.7} & 39.3\sd{1.6} \\ %
DINOv2-L & 16.0 & 63.3\sd{3.7} & 72.9\sd{5.8} & \textbf{61.5} & 81.4\sd{1.2} & 82.4\sd{2.1} & \textbf{27.1} & 52.0\sd{0.2} & 51.6\sd{0.7} \\ %
DINOv3-L & 9.2 & 54.0\sd{1.6} & 52.5\sd{4.6} & 52.2 & \textbf{86.0}\sd{1.8} & \textbf{83.4}\sd{2.9} & 24.7 & 53.8\sd{1.8} & 52.9\sd{0.8} \\ %
DINOv3-H+ & 10.7 & 49.6\sd{2.0} & 56.5\sd{3.4} & 48.9 & 79.7\sd{0.7} & 78.4\sd{1.6} & 19.7 & \textbf{56.7}\sd{0.3} & \textbf{56.4}\sd{2.2} \\ %
\midrule
\multicolumn{10}{@{}l}{\textit{Video encoder, 8-frame clips}} \\
InternVideo2-1B & 9.5 & 30.8\sd{1.6} & 30.5\sd{1.0} & 55.5 & 74.4\sd{1.7} & 76.0\sd{2.3} & 18.7 & 34.6\sd{0.4} & 31.8\sd{1.0} \\ %
\midrule
\multicolumn{10}{@{}l}{\textit{Image encoders, the same 8 frames}} \\
MiewID & \textbf{27.5} & \textbf{76.6}\sd{0.5} & \textbf{80.7}\sd{3.3} & 47.6 & 65.7\sd{2.0} & 65.2\sd{3.0} & 21.5 & 27.6\sd{1.4} & 28.0\sd{2.1} \\ %
MegaDescriptor-L & 23.0 & 52.5\sd{0.8} & 75.7\sd{1.1} & 40.2 & 58.0\sd{2.2} & 59.9\sd{2.3} & 17.0 & 20.8\sd{1.3} & 22.2\sd{0.6} \\ %
ViT-L (IN-21k) & 13.9 & 47.9\sd{1.1} & 65.6\sd{4.2} & 49.0 & 73.6\sd{1.5} & 70.9\sd{2.6} & 19.6 & 35.9\sd{2.6} & 38.8\sd{4.7} \\ %
DINOv2-L & 6.6 & 59.1\sd{4.9} & 63.4\sd{5.5} & \textbf{61.9} & 78.9\sd{0.1} & \textbf{83.8}\sd{1.6} & \textbf{25.9} & 52.4\sd{1.7} & 52.2\sd{3.2} \\ %
DINOv3-L & 6.8 & 59.5\sd{2.0} & 54.6\sd{4.7} & 50.9 & \textbf{82.4}\sd{1.0} & 81.1\sd{3.1} & 21.1 & 53.3\sd{1.0} & \textbf{54.0}\sd{2.1} \\ %
DINOv3-H+ & 8.8 & 56.0\sd{1.2} & 57.9\sd{2.1} & 47.3 & 81.0\sd{0.9} & 78.2\sd{1.4} & 19.2 & \textbf{54.8}\sd{1.2} & 53.5\sd{0.8} \\ %
\bottomrule
\end{tabular}
}
\end{table*}

\subsection{Question 2}
\label{sec:app-q2}

\Cref{tab:factors} gives the values of \cref{fig:factors} with their standard deviation over the three seeds.

\begin{table*}[t]
  \centering
  \caption{The values of \cref{fig:factors}: differences B $-$ A between frozen heads in BAKS and mAP points, on 16 test frames unless stated. For each seed, the difference is averaged over the ten image encoders. The table gives the mean \sd{sd} over the three seeds. $^{\ast}$Four encoders.}
  \label{tab:factors}
  \footnotesize
  \setlength{\tabcolsep}{4pt}
  \begin{tabular}{@{}lrrrrrr@{}}
\toprule
& \multicolumn{2}{c}{\bat{}} & \multicolumn{2}{c}{\polar{}} & \multicolumn{2}{c}{\grizzly{}} \\
\cmidrule(lr){2-3} \cmidrule(lr){4-5} \cmidrule(l){6-7}
Comparison (A $\to$ B) & $\Delta$BAKS & $\Delta$mAP & $\Delta$BAKS & $\Delta$mAP & $\Delta$BAKS & $\Delta$mAP \\
\midrule
\multicolumn{7}{@{}l}{\textit{More test frames}} \\
\quad Single-1: $1\to16$ test frames & +16.7\sd{1.6} & +22.7\sd{1.0} & +8.7\sd{0.9} & +12.9\sd{0.2} & +11.2\sd{0.6} & +11.9\sd{0.0} \\ %
\quad Attn-16: $16\to$ all test frames & +5.5\sd{0.6} & +6.2\sd{0.1} & $-$0.1\sd{0.6} & +0.9\sd{0.1} & +0.9\sd{1.2} & +1.2\sd{0.0} \\ %
\multicolumn{7}{@{}l}{\textit{More training frames}} \\
\quad Single-1 $\to$ Mean-16 & $-$1.4\sd{0.4} & $-$5.1\sd{1.8} & $-$2.2\sd{1.3} & $-$6.5\sd{0.4} & +0.4\sd{1.0} & $-$0.6\sd{0.2} \\ %
\multicolumn{7}{@{}l}{\textit{Frame weighting}} \\
\quad Mean-16 $\to$ Attn-16 & +13.1\sd{1.0} & +13.7\sd{1.0} & $-$0.3\sd{1.0} & +0.3\sd{0.5} & $-$0.8\sd{0.9} & +1.2\sd{0.2} \\ %
\quad Mean-16 $\to$ Attn-16, all test frames & +15.9\sd{0.7} & +15.2\sd{0.8} & $-$0.7\sd{0.6} & +0.6\sd{0.4} & $-$0.4\sd{0.4} & +1.7\sd{0.2} \\ %
\quad Attn-16: equal $\to$ learned weights & +19.2\sd{0.9} & +20.0\sd{1.2} & 0.0\sd{1.4} & +0.9\sd{0.3} & +1.0\sd{1.0} & +3.2\sd{0.2} \\ %
\multicolumn{7}{@{}l}{\textit{Frame order$^{\ast}$}} \\
\quad Time-Tf: shuffled $\to$ ordered test frames & +0.8\sd{0.4} & +1.0\sd{0.2} & +0.2\sd{1.0} & +0.3\sd{0.1} & $-$0.4\sd{1.3} & +1.1\sd{0.2} \\ %
\quad Set-Tf $\to$ Time-Tf & $-$10.3\sd{1.7} & $-$8.4\sd{2.4} & +1.8\sd{2.4} & +0.6\sd{1.0} & +0.7\sd{1.2} & $-$1.6\sd{0.6} \\ %
\bottomrule
\end{tabular}

\end{table*}

\subsubsection{More test frames}
\label{sec:suppl-budget}
\Cref{tab:budget} gives the BAKS of the task models and the frozen heads on 1, 4, 16 and all test frames.
On one test frame, Mean-16 scores lower than Single-1 on every dataset.
The number of frames behind ``all'' differs between tracklets. \bat{} tracklets have 45--80 frames (median 80), \polar{} tracklets 19--205 (median 78) and \grizzly{} tracklets 13--1,214 (median 225.5). On \polar{} and \grizzly{}, the shortest tracklets have fewer than 20 frames, so 16 test frames cover almost all of them.

\begin{table*}[t]
  \centering
  \caption{BAKS (\%) on $T$ test frames per query and gallery tracklet, without retraining (the values of \cref{fig:frames}). Task models: mean over three seeds. Frozen heads: mean over the ten image encoders and three seeds. The task models are scored again for every $T$. Their values can differ from \cref{tab:main}, where each model is tested on the frames of its own recipe (\cref{tab:recipes}). $^{\ast}$DSTFormer: every tracklet is fed as 243 frames, its maximum input length. Longer tracklets are sampled evenly, and shorter ones are mirror-padded.}
  \label{tab:budget}
  \footnotesize
  \setlength{\tabcolsep}{3pt}
  \begin{tabular}{@{}lcccccccccccc@{}}
\toprule
& \multicolumn{4}{c}{\bat{}} & \multicolumn{4}{c}{\polar{}} & \multicolumn{4}{c}{\grizzly{}} \\
\cmidrule(lr){2-5} \cmidrule(lr){6-9} \cmidrule(l){10-13}
$T$ & 1 & 4 & 16 & all & 1 & 4 & 16 & all & 1 & 4 & 16 & all \\
\midrule
MiewID & 73.3 & 79.9 & 83.9 & 82.3 & 62.4 & 65.6 & 66.9 & 67.0 & 31.5 & 35.9 & 35.5 & 35.4 \\ %
PiT & 41.2 & 56.9 & 64.5 & 62.7 & 57.4 & 66.1 & 66.0 & 67.0 & 21.7 & 25.9 & 29.9 & 29.4 \\ %
GLTR & 12.1 & 31.2 & 47.9 & 53.6 & 49.1 & 57.5 & 60.6 & 60.7 & 14.9 & 18.0 & 18.8 & 19.5 \\ %
\midrule
GaitSet & 10.3 & 30.6 & 58.8 & 70.3 & 14.9 & 25.5 & 33.9 & 32.0 & 6.4 & 11.6 & 19.8 & 20.4 \\ %
DeepGaitV2 & 12.9 & 24.1 & 62.8 & 69.7 & 17.8 & 31.3 & 42.7 & 43.2 & 5.7 & 12.1 & 20.0 & 21.7 \\ %
\midrule
GaitGraph2 & 5.6 & 6.9 & 15.0 & 46.5 & 7.8 & 6.4 & 18.9 & 39.9 & 3.4 & 4.9 & 9.9 & 17.0 \\ %
DSTFormer & 5.3 & 5.8 & 27.2 & 44.2$^{\ast}$ & 6.8 & 12.3 & 15.2 & 15.5$^{\ast}$ & 5.9 & 8.0 & 10.5 & 9.7$^{\ast}$ \\ %
\midrule
\multicolumn{13}{@{}l}{\textit{Frozen heads, mean over the encoders}} \\
Zero-shot & 10.4 & 9.9 & 15.5 & 18.4 & 37.5 & 47.1 & 48.6 & 48.0 & 14.5 & 17.3 & 19.6 & 19.9 \\ %
Single-1 & 33.1 & 41.6 & 49.9 & 50.0 & 63.0 & 71.1 & 71.7 & 72.4 & 26.6 & 36.4 & 37.8 & 38.1 \\ %
Mean-16 & 24.3 & 37.1 & 48.5 & 51.3 & 55.5 & 67.4 & 69.4 & 69.8 & 21.8 & 33.2 & 38.2 & 38.7 \\ %
Attn-16 & 23.5 & 48.4 & 61.6 & 67.2 & 55.9 & 66.1 & 69.2 & 69.1 & 20.3 & 31.6 & 37.4 & 38.3 \\ %
\bottomrule
\end{tabular}

\end{table*}

\subsubsection{Frame weighting}
\label{sec:suppl-f16a}
\begin{figure*}[t]
  \centering
  \input{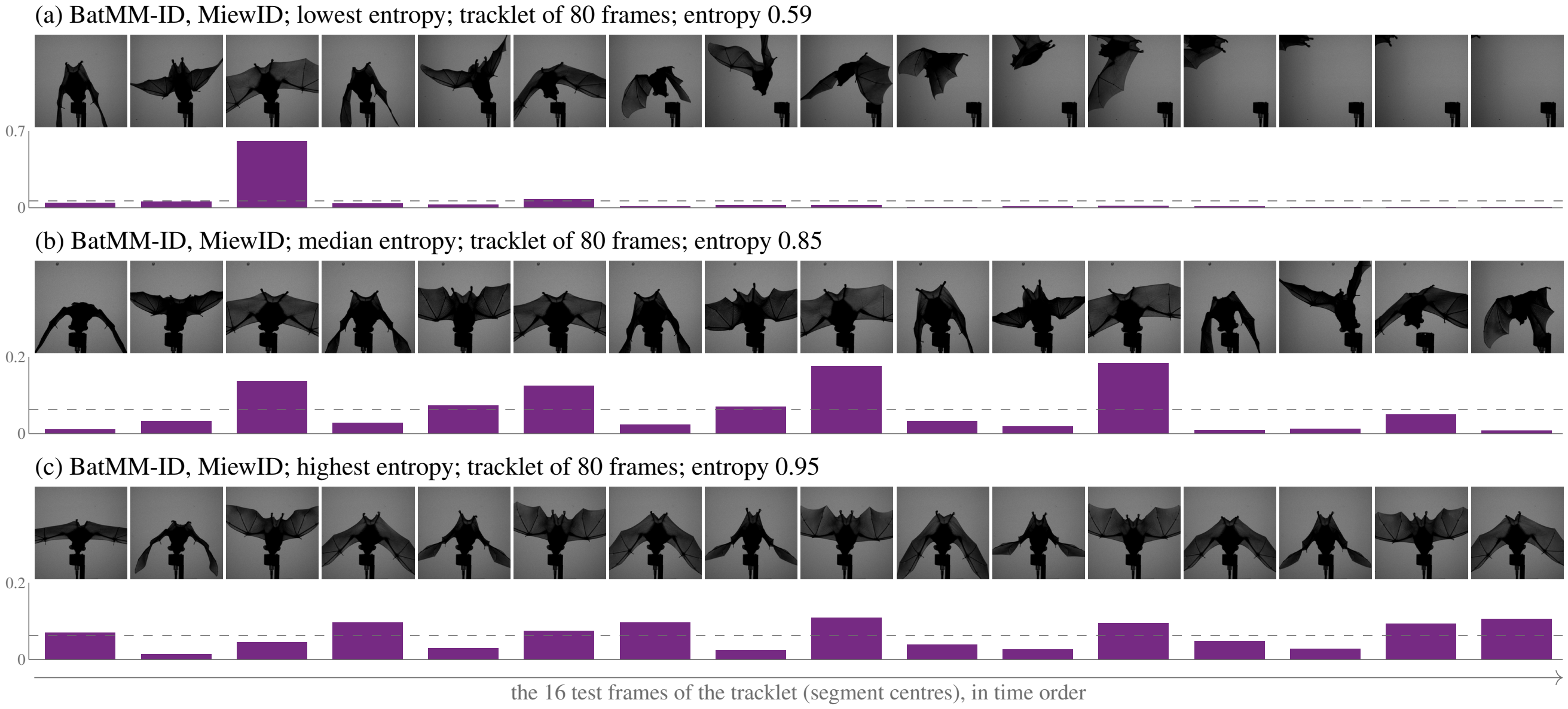}
  \caption{Learned frame weights of Attn-16 on \bat{}, with MiewID features (seed 0). Rows: test queries that Attn-16 identifies and the same head with equal weights does not (\attnCandidatesBatVID{} of \attnQueriesBatVID{} queries). We show the queries of lowest, median and highest attention entropy among these. The rule was fixed in advance. Thumbnails: the 16 test frames in time order, cropped around the animal. Bars: the weight of each frame as the mean over the 8 attention heads. Each row has its own scale, with the top value at the left. Dashed: the equal weight $1/16$. Entropy: relative to $\log 16$, so equal weights give 1. Mean entropy over all test queries: \attnMeanEntropyBatVID{}.}
  \label{fig:attention}
\end{figure*}

\begin{figure*}[t]
  \centering
  \input{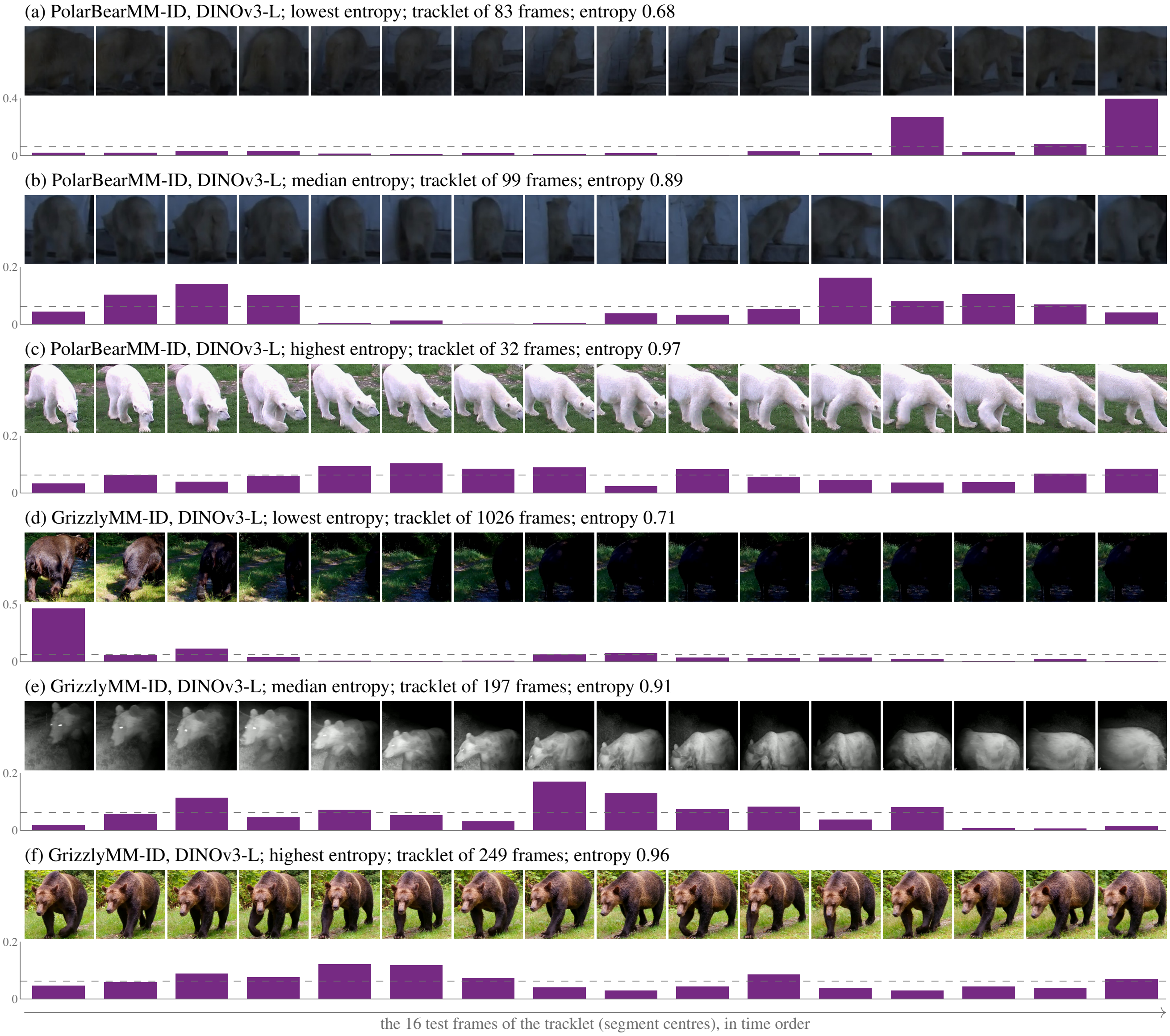}
  \caption{Learned frame weights of Attn-16 on the bears, with DINOv3-L features (seed 0). Rows and layout as in \cref{fig:attention}. The rows are chosen among \attnCandidatesPolar{} of \attnQueriesPolar{} queries on \polar{} and \attnCandidatesGrizzlyVID{} of \attnQueriesGrizzlyVID{} on \grizzly{}. Mean entropy over all test queries: \attnMeanEntropyPolar{} (\polar{}) and \attnMeanEntropyGrizzlyVID{} (\grizzly{}).}
  \label{fig:attention-bears}
\end{figure*}

\Cref{fig:attention,fig:attention-bears} show the learned weights on nine test tracklets. Attn-16 identifies these tracklets, whereas the same head with equal weights does not.
This is the case for \attnCandidatesBatVID{} of the \attnQueriesBatVID{} test queries on \bat{}, \attnCandidatesPolar{} of \attnQueriesPolar{} on \polar{} and \attnCandidatesGrizzlyVID{} of \attnQueriesGrizzlyVID{} on \grizzly{}. Per dataset, we show the tracklets of lowest, median and highest attention entropy among them.

The weights are most concentrated in the tracklets of lowest entropy, where one frame receives \attnMaxA{} of the weight on \bat{}, \attnMaxD{} on \polar{} and \attnMaxG{} on \grizzly{}.
For median entropy, the largest weight is two to three times the equal weight.
The frames with the highest weights show a bat with open wings or, for the bears, the face or the whole side.
The tracklets of highest entropy differ from this. Their largest weight is below twice the equal weight, and the animal looks similar in all frames.
In these examples, the head therefore weights frames unequally when the frames of a tracklet differ in what they show.

\begin{table*}[t]
  \centering
  \caption{The heads of the frame-order comparison per encoder: BAKS (\%) on 16 test frames, as the mean over three seeds. Shuffled: Time-Tf with its test frames shuffled (\cref{tab:heads-recipe}). Bold: best head per encoder and dataset.}
  \label{tab:order-heads}
  \footnotesize
  \setlength{\tabcolsep}{3pt}
  \resizebox{\textwidth}{!}{\begin{tabular}{@{}lccccccccccccccc@{}}
\toprule
& \multicolumn{5}{c}{\bat{}} & \multicolumn{5}{c}{\polar{}} & \multicolumn{5}{c}{\grizzly{}} \\
\cmidrule(lr){2-6} \cmidrule(lr){7-11} \cmidrule(l){12-16}
Encoder & Mean-16 & Attn-16 & Set-Tf & Time-Tf & shuffled & Mean-16 & Attn-16 & Set-Tf & Time-Tf & shuffled & Mean-16 & Attn-16 & Set-Tf & Time-Tf & shuffled \\
\midrule
MiewID & 74.8 & 88.1 & \textbf{89.2} & 85.7 & 85.0 & 67.6 & 68.1 & 65.1 & 68.2 & \textbf{68.6} & \textbf{30.8} & 29.4 & 28.8 & 29.1 & 28.7 \\ %
DINOv2-L & 64.6 & \textbf{71.0} & 63.7 & 53.8 & 51.5 & 81.5 & \textbf{84.1} & 79.6 & 81.1 & 80.7 & 51.4 & \textbf{51.5} & 48.6 & 49.5 & 49.6 \\ %
DINOv3-L & 55.0 & \textbf{56.3} & 55.6 & 41.6 & 41.3 & 83.6 & \textbf{84.6} & 82.9 & 83.6 & 83.7 & 55.6 & \textbf{55.7} & 52.0 & 53.6 & 54.8 \\ %
DINOv3-H+ & 50.0 & 54.1 & \textbf{60.1} & 46.3 & 46.3 & \textbf{80.8} & 77.5 & 78.0 & 80.0 & 79.1 & \textbf{57.0} & 56.6 & 52.5 & 52.4 & 52.9 \\ %
\bottomrule
\end{tabular}
}
\end{table*}

\subsubsection{Frame order}
\label{sec:suppl-temporal}
Set-Tf and Time-Tf are trained on the two encoders with the highest Mean-16 BAKS on the test split of each dataset. These are four encoders in total (\cref{tab:ladder-full}). Since these encoders were chosen on test, the FF baseline does not include Set-Tf and Time-Tf.
\Cref{tab:order-heads} gives the BAKS of both heads per encoder, next to Mean-16 and Attn-16. It also gives the BAKS of Time-Tf on shuffled test frames. For single encoders, shuffling changes the BAKS by up to 2.3 points. On \bat{}, Time-Tf scores below Set-Tf for all four encoders.

\end{document}